\RequirePackage{float}
\documentclass[pdflatex,sn-nature]{sn-jnl}

\usepackage{graphicx}%
\usepackage{multirow}%
\usepackage{amsmath,amssymb,amsfonts}%
\usepackage{amsthm}%
\usepackage[title]{appendix}%
\usepackage{xcolor}%
\usepackage{textcomp}%
\usepackage{manyfoot}%
\usepackage{booktabs}%
\usepackage{algorithm}%
\usepackage{algorithmicx}%
\usepackage{algpseudocode}%
\usepackage{listings}%

\usepackage{makecell}

\usepackage{hyperref}

\usepackage{tabularx}
\usepackage{array}

\usepackage{quantikz}
\usepackage{placeins}
\hypersetup{bookmarksdepth=2,
  pdftitle={Programmable quantum alternating minimization circuits for multiple learning objectives},
  pdfauthor={Jiaye Li, Hang Xu, Jinjing Shi and Shichao Zhang}}
\usepackage{needspace}
\theoremstyle{thmstyleone}%
\theoremstyle{thmstyletwo}%

\theoremstyle{thmstylethree}%
\unnumbered

\begin{document}
\interdisplaylinepenalty=10000

\title[Programmable quantum alternating minimization]{Programmable quantum alternating minimization circuits for multiple learning objectives}

\author[1]{\fnm{Jiaye} \sur{Li}}\email{lijiaye@csu.edu.cn}

\author[2]{\fnm{Hang} \sur{Xu}}\email{xuhangcse@csu.edu.cn}

\author*[1]{\fnm{Jinjing} \sur{Shi}}\email{shijinjing@csu.edu.cn}

\author*[3]{\fnm{Shichao} \sur{Zhang}}\email{zhangsc@gxnu.edu.cn}

\affil*[1]{\orgdiv{The School of Electronic Information}, \orgname{Central South University}, \orgaddress{\street{Lushan South Road}, \city{Changsha}, \postcode{410083}, \state{Hunan}, \country{China}}}

\affil[2]{\orgdiv{The School of Computer Science and Engineering}, \orgname{Central South University}, \orgaddress{\street{Lushan South Road}, \city{Changsha}, \postcode{410083}, \state{Hunan}, \country{China}}}

\affil*[3]{\orgdiv{School of Computer Science and Engineering}, \orgname{Guangxi Normal University}, \orgaddress{\street{Yucai Road}, \city{Guilin}, \postcode{541004}, \state{Guangxi}, \country{China}}}

\abstract{
Optimization algorithms underpin the efficiency and scalability of machine learning by translating learning objectives into parameter updates. However, quantum optimization across objectives requires programmable selection, reusable updates and coherent training. Here we introduce programmable dual-block quantum alternating minimization, using an objective register to select losses and regularizers and numerical descriptors to drive shared conditional updates across compatible objectives. Reversible finite-precision updates and uncomputation enable coherent prediction without intermediate measurements or classical feedback. Circuit simulations show that adding a ninth rating loss within fixed descriptor slots requires 36 additional native logical gates for both one and four update rounds. For eight losses and four rounds on an $8 \times 8$ matrix, circuit sharing reduces gate counts by 83.7\% relative to independent objective branches. Simulated interference confirms correct phase marking and workspace cleanup. For the considered rational penalty family, nine binary fractional bits suffice to preserve exact conditional updates, while circuit simulations characterize resource requirements across numerical precisions and objective capacities.
}

\keywords{Quantum machine learning, Quantum optimization, Alternating minimization}

\maketitle

\section{Introduction}
\label{sec:introduction}

Optimization algorithms underpin machine learning by translating learning objectives into executable parameter updates~\cite{li2026adaptive,guan2026advancing,hsu2026mechanistic}, thereby governing the convergence, computational cost and scalability of model training~\cite{11694238,kim2026optimizing,mele2026machine}. Quantum machine learning likewise relies on optimization, but its implementation must accommodate the principles of quantum information processing~\cite{havlivcek2019supervised,liu2024towards,10366842,10564586,caro2022generalization}. When training and prediction are to remain coherent, obtaining optimal model parameters alone is insufficient; optimization must integrate \textbf{reversible parameter updates, prediction retention and uncomputation}~\cite{11320454,11262191,biamonte2017quantum,gil2024understanding,hoch2025quantum}. Developing optimization frameworks that reconcile these requirements is fundamental to connecting quantum learning models with their computational implementations and characterizing the resources required for training and prediction~\cite{huang2021power,cerezo2022challenges,sauceda2022bigdml,cho2024machine,alexeev2025artificial}.

Recent advances in quantum optimization encompass hybrid iterative methods, quantum-state updates and specialized circuit constructions~\cite{jerbi2023quantum,jerbi2024shadows}. The qBang optimizer combines approximate Fisher information matrix updates with momentum to improve variational quantum optimization~\cite{fitzek2024optimizing}, while quantum gradient and subgradient estimation methods support convex optimization under noisy function-value access~\cite{kim2026fast}. Quantum alternating direction methods employ singular value transformation for semidefinite programming~\cite{nie2026quantum}, and nested quantum circuit learning extends gradient-based optimization to polynomial objectives~\cite{li2026learning}. Specialized optimization circuits have also enabled robust quantum feature selection~\cite{10829386}. Beyond iterative optimization, Prog-QAOA compiles objective evaluation and constraint verification into quantum circuits~\cite{bako2025prog}, whereas dynamical simulation addresses continuous optimization through coherent quantum evolution~\cite{catli2026efficient}. Despite these advances, programmable objective representations
and quantum update mechanisms do not by themselves ensure \textbf{cross-objective circuit reuse, coherent prediction and numerical reliability} under finite-precision constraints.

\begin{figure*}[t]
	\centering
	\includegraphics[width=\textwidth]{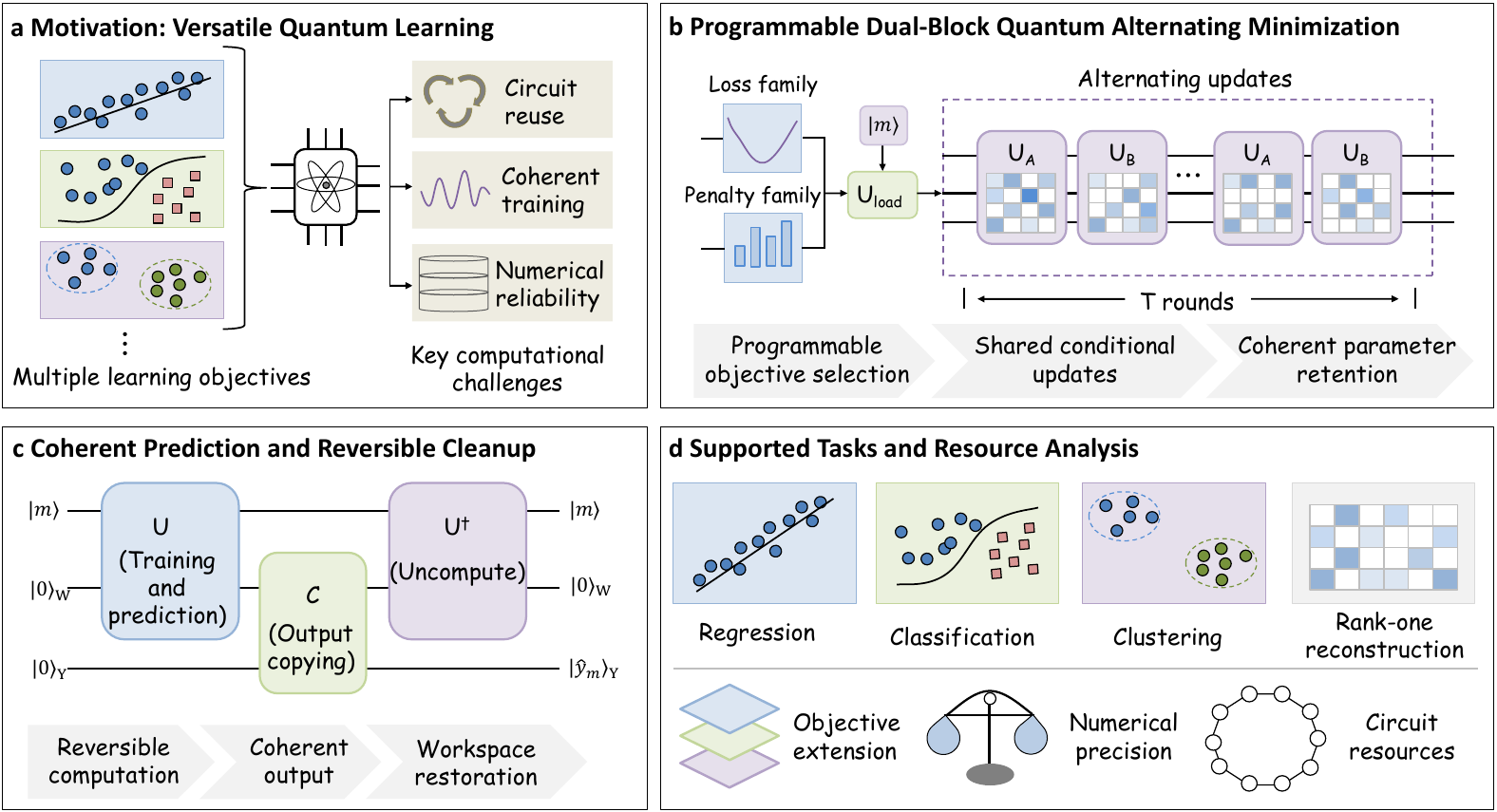}
\caption{\textbf{Overview of programmable quantum alternating
		minimization for multiple learning objectives.}
	\textbf{a,} Motivation for programmable quantum learning across
	diverse objectives, highlighting three challenges: circuit reuse,
	coherent training and numerical reliability.
	\textbf{b,} Programmable dual-block quantum alternating
	minimization. The objective register $\lvert m\rangle$
	controls the loading of objective-specific numerical descriptors
	through $U_{\mathrm{load}}$. Reversible conditional update
	operators $U_{\mathrm{A}}$ and $U_{\mathrm{B}}$ alternately optimize the two parameter
	blocks over $T$ rounds, enabling circuit reuse within compatible
	objective families while retaining the intermediate information
	required for coherent prediction.
	\textbf{c,} Coherent numerical prediction through a
	compute--copy--uncompute procedure. The reversible operator
	$U$ performs objective loading, training and prediction
	computation. The copying operator $C$ transfers the
	computational-basis encoding of the prediction to a separate
	output register $\mathrm{Y}$ through bitwise XOR.
	The inverse operator $U^\dagger$ restores the workspace
	$\mathrm{W}$ to its initial state while preserving the
	prediction output $\lvert\widehat{y}_m\rangle_{\mathrm{Y}}$.
	The procedure acts coherently on superpositions of objective
	addresses without intermediate measurements or classical
	feedback. Unchanged data, initialization and query registers
	are omitted for clarity.
	\textbf{d,} Representative learning tasks and resource analyses,
	including regression, classification, clustering and rank-one
	matrix reconstruction, together with objective extension,
	numerical precision and circuit resource characterization.}
	\label{fig:framework_overview}
\end{figure*}

These considerations raise three interrelated challenges in programmable quantum learning (Fig.~\ref{fig:framework_overview}a). First, \textbf{cross-objective circuit reuse} remains challenging because variations in loss functions and regularizers can alter conditional minimizers and their computational requirements. Identifying reusable computational structures and quantifying the marginal cost of objective extension are therefore essential. Second, \textbf{coherent training and prediction} require reversible parameter updates, prediction retention and uncomputation, which are not directly supported by hybrid optimization procedures relying on intermediate measurements and classical feedback. Third, \textbf{numerical reliability and circuit resource requirements} remain fundamental challenges in reversible optimization. Finite-precision representations can alter conditional minimizers and their resulting predictions, while increasing numerical precision and objective capacity can incur additional circuit costs. Establishing precision
guarantees and characterizing the associated resource requirements are therefore essential. Addressing these
challenges calls for a unified framework that integrates objective programmability, reversible optimization, coherent prediction and numerical reliability.

Here we introduce \textbf{programmable dual-block quantum alternating minimization}, a reversible optimization framework that separates objective-specific numerical descriptors from reusable conditional computations. An objective register selects pre-encoded losses and regularizers, while reversible operators alternately optimize two parameter blocks over a prescribed number of finite-precision update rounds (Fig.~\ref{fig:framework_overview}b). The framework integrates programmable objective selection, shared conditional updates and coherent prediction without intermediate measurements or classical feedback (Fig.~\ref{fig:framework_overview}c). The main contributions of this work are threefold.

\begin{enumerate}
	\item \textbf{Programmable optimization with cross-objective circuit reuse.}
	We derive shared conditional update mechanisms based on loss differences and penalty increments, enabling compatible objectives to reuse computational structures within each objective family (Supplementary Figs.~1 and~2). Under a fixed descriptor-slot architecture, incorporating a ninth rating loss requires only 36 additional native logical gates for both one and four update rounds. For eight losses and four rounds on an $8\times8$ matrix, circuit sharing reduces the native logical gate count by 83.7\% relative to independent objective branches (Fig.~\ref{fig:circuit_reuse}).

	\item \textbf{Coherent training and prediction through reversible computation.}
	We integrate finite-precision parameter updates, numerical prediction, conditional phase marking and uncomputation within a reversible circuit architecture. This construction enables coherent execution across superpositions of objective addresses while retaining prediction information and restoring the workspace. Ideal logical circuit simulations verify the correctness of phase marking, coherence preservation and workspace restoration (Fig.~\ref{fig:coherent_prediction}).

\item \textbf{Finite-precision guarantees and circuit resource characterization.} We establish sufficient precision conditions for preserving exact conditional updates and characterize circuit costs across numerical precisions, objective capacities, matrix sizes and update rounds (Figs.~\ref{fig:circuit_reuse} and \ref{fig:precision_capacity}). For the considered rational penalty family, nine binary fractional bits suffice to preserve exact conditional updates. Experiments across regression, classification, clustering and rank-one matrix reconstruction validate the applicability of the framework (Fig.~\ref{fig:framework_overview}d; Table~\ref{tab:learning_performance}).
\end{enumerate}

\section{Results and discussions}
\label{sec:results}

We evaluate programmable dual-block quantum alternating minimization along three dimensions: circuit reuse and extension across learning objectives, coherence preservation during training and prediction, and numerical reliability and circuit resource requirements. Our evaluation combines exhaustive finite-domain verification, predictive performance on synthetic and public datasets, reversible circuit simulation and resource characterization across numerical precisions and objective capacities. All circuit experiments are conducted on classical computers under an ideal logical gate model, with resource accounting including forward computation, output delivery and uncomputation.

\subsection{Learning performance across multiple objectives}
\label{sec:results_learning}

We first evaluate the ability of the programmable dual-block
framework to accommodate learning objectives with distinct
mathematical structures. Four representative tasks are considered:
Lasso regression, linear support vector machine classification,
two-center clustering and rank-one matrix reconstruction.
Each task comprises two finite-domain parameter blocks with
nine candidates per block. A task register selects the corresponding
objective evaluation and prediction rules, while the conditional
selection and reversible output mechanisms are shared across tasks.

To assess the correctness and predictive performance of the
framework, we consider finite-domain adaptations of
qBang~\cite{fitzek2024optimizing},
2-QNSCD~\cite{sohail2025quantum},
ICD~\cite{lai2026interpolation} and
Prog-QAOA~\cite{bako2025prog}, together with two deterministic
reference solvers. The classical alternating solver follows
the general principle of block-coordinate optimization
\cite{lyu2025block} and implements the same conditional update
rules as the proposed circuit, whereas the exact direct solver
exhaustively evaluates all 81 candidate parameter combinations. The input encoding, reference solutions and evaluation panels are described in Supplementary Methods~5.

\begin{table*}[t]
	\centering
	\caption{Learning performance across four optimization tasks}
	\label{tab:learning_performance}
	\small
	\setlength{\tabcolsep}{2pt}
	\renewcommand{\arraystretch}{1.35}
	\renewcommand{\tabularxcolumn}[1]{m{#1}}

	\begin{tabularx}{\linewidth}{
			@{}
			>{\raggedright\arraybackslash}m{0.19\linewidth}
			*{7}{>{\centering\arraybackslash}X}
			@{}
		}
		\toprule
		\textbf{Task / Metric}
		& \textbf{qBang}
		& \shortstack{\textbf{2-}\\\textbf{QNSCD}}
		& \textbf{ICD}
		& \shortstack{\textbf{Prog-}\\\textbf{QAOA}}
		& \textbf{Alt.}
		& \textbf{Direct}
		& \textbf{Ours} \\
		\midrule

		Regression\newline
		(MSE $\downarrow$)
		& 0.6813
		& 0.9223
		& 0.8719
		& 0.2730
		& \textbf{0.2148}
		& \textbf{0.2148}
		& \textbf{0.2148} \\

		Classification\newline
		(Accuracy $\uparrow$)
		& 0.7766
		& 0.7813
		& 0.7922
		& \textbf{0.8438}
		& \textbf{0.8438}
		& \textbf{0.8438}
		& \textbf{0.8438} \\

		Clustering\newline
		(ARI $\uparrow$)
		& 0.8312
		& 0.8492
		& 0.8893
		& 0.8913
		& \textbf{0.9922}
		& \textbf{0.9922}
		& \textbf{0.9922} \\

		Reconstruction\newline
		(MSE $\downarrow$)
		& 0.4297
		& 0.4344
		& 0.3922
		& 0.3008
		& \textbf{0.2656}
		& \textbf{0.2656}
		& \textbf{0.2656} \\
		\bottomrule
	\end{tabularx}

	\vspace{2mm}
	\begin{minipage}{\linewidth}
		\footnotesize
		Values are means over 32 held-out instances per task,
		with ten runs per instance for each stochastic optimizer.
		The four stochastic optimizers are finite-domain adaptations.
		Alt., classical alternating minimization;
		Direct, exact finite-domain solver;
		Ours, shared dual-block quantum alternating minimization.
		MSE, mean squared error; ARI, adjusted Rand index.
		Bold values indicate the best or tied-best performance
		based on unrounded values. Only mean values are reported
		because run-level dispersion estimates are unavailable.
	\end{minipage}
\end{table*}

Exhaustive verification over 4,096 admissible training inputs
per task shows that the proposed circuit recovers the canonical
optimal model in every case using seven fixed initializations
and two alternating update rounds. The recovered parameters
agree exactly with those obtained by both deterministic reference
solvers, verifying the correctness of the reversible implementation
over the considered finite domains.

Table~\ref{tab:learning_performance} summarizes the predictive
performance over 32 held-out instances per task, with each
stochastic optimizer evaluated over ten runs per instance.
The proposed framework achieves a regression mean squared
error (MSE) of 0.2148, a classification accuracy of 84.38\%,
an adjusted Rand index (ARI) of 0.9922 and a reconstruction
MSE of 0.2656, matching both deterministic reference solvers.
Among the evaluated stochastic implementations, Prog-QAOA
matches the classification accuracy of the proposed framework,
whereas all four yield higher regression and reconstruction
errors and lower clustering ARIs. The additional held-out evaluations follow the same pattern (Supplementary Methods~6).

The exact agreement with the deterministic reference solvers
demonstrates that reversible execution preserves the learning
behavior of the underlying finite-domain optimization procedure.
The comparisons with stochastic optimizers characterize solution
quality under the evaluated implementations rather than computational
advantages under matched resource budgets. Together, these results
establish that structurally distinct learning objectives can be
accommodated within a common reversible optimization framework
while preserving their prescribed conditional update rules.

\subsection{Circuit reuse and objective extension}
\label{sec:results_reuse}

We next investigate whether incorporating multiple learning objectives
requires replicating their optimization circuits. To this end, we
compare shared conditional updates with independently compiled
objective branches across eight rating losses, three matrix layouts
and two update-round configurations. Both implementations use identical
admissible input domains, learning objectives and prediction interfaces.

\begin{figure*}[t]
	\centering
	\includegraphics[width=\textwidth]{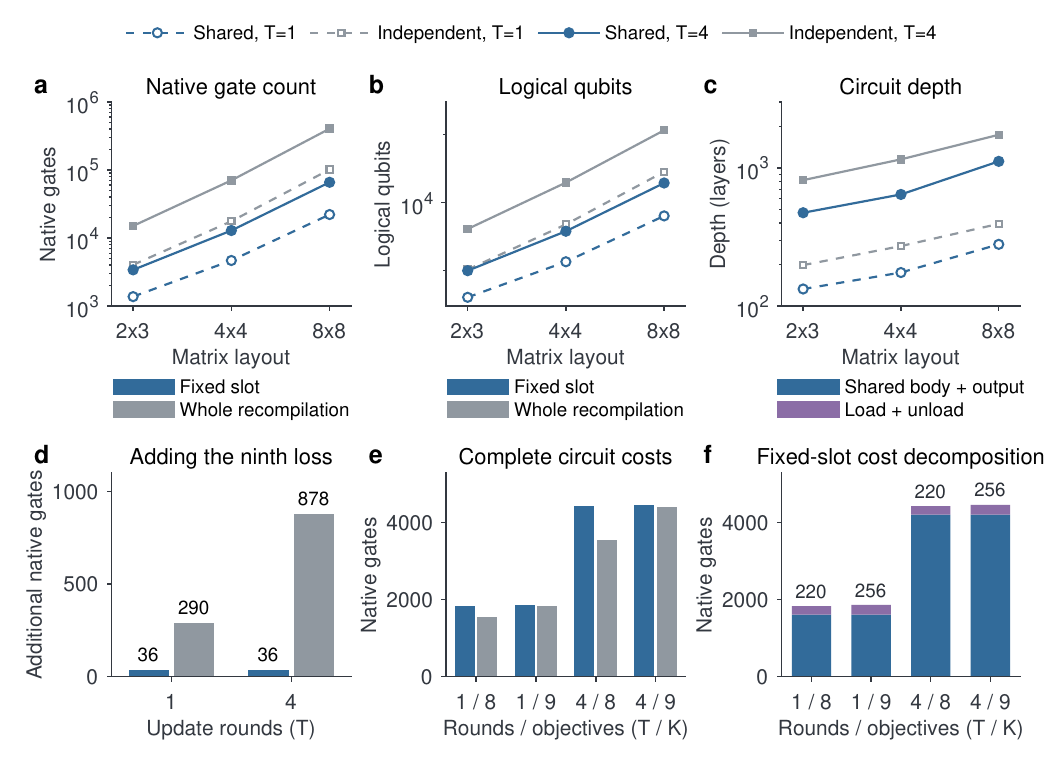}
\caption{\textbf{Circuit reuse and objective extension in programmable quantum alternating minimization.}
	\textbf{a--c,} Native logical gate counts (\textbf{a}),
	logical qubit counts (\textbf{b}) and circuit depths
	(\textbf{c}) for shared conditional updates and independent
	objective branches across eight rating losses and matrix
	layouts of $2\times3$, $4\times4$ and $8\times8$.
	Dashed and solid lines denote one ($T=1$) and four
	($T=4$) alternating update rounds, respectively.
	\textbf{d,} Additional native logical gates required to
	incorporate a ninth rating loss using fixed descriptor
	slots or whole-catalog recompilation.
	\textbf{e,} Total circuit gate counts for the two
	compilation strategies with eight and nine enabled
	objectives, illustrating the trade-off between total
	circuit cost and objective extension overhead.
	\textbf{f,} Decomposition of the fixed-slot circuit cost.
	Shared body + output comprises forward computation,
	output writing and uncomputation of the shared
	computational body. Load + unload denotes objective
	descriptor loading and its inverse operation, with
	numerical annotations indicating their combined gate
	counts.
	Panels \textbf{d--f} use a fixed $2\times3$ matrix layout,
	a four-qubit objective address register and seven-bit
	descriptors.
	$T$ denotes the number of alternating update rounds,
	and $K$ denotes the number of enabled objectives.
	Native logical gate counts include $X$, controlled-$X$
	and doubly controlled-$X$ gates throughout forward
	computation, output delivery and uncomputation.
	All resource counts are obtained from ideal logical
	circuit compilations.}
	\label{fig:circuit_reuse}
\end{figure*}

Circuit sharing reduces the native logical gate count across all six
evaluated configurations (Fig.~\ref{fig:circuit_reuse}a). For four alternating update rounds,
the gate count decreases from 15,100 to 3,412 for a $2\times3$ matrix,
from 70,494 to 12,922 for a $4\times4$ matrix, and from 405,502 to
66,118 for an $8\times8$ matrix, corresponding to reductions of
77.4\%, 81.7\% and 83.7\%, respectively. The increasing relative
savings across the tested matrix layouts highlight the benefits of
sharing conditional computations as the underlying optimization
circuit grows.

Circuit sharing also reduces logical qubit requirements and circuit
depth. For the $8\times8$ matrix with four update rounds, the number
of logical qubits decreases from 115,382 to 19,366, while the circuit
depth decreases from 1,739 to 1,116 (Fig.~\ref{fig:circuit_reuse}b,c). Thus, the gate-count
reduction is accompanied by substantial savings in logical workspace
rather than an increase in qubit requirements. Comparisons across
alternative sharing and compilation strategies exhibit consistent
resource reductions.

To quantify the cost of extending the objective catalog, we consider
a fixed $2\times3$ matrix layout with a four-qubit objective address
register and seven-bit numerical descriptors. Incorporating a ninth
rating loss into the fixed-slot architecture requires only 36 additional
native logical gates for both one and four update rounds. By contrast,
recompiling the entire objective catalog requires 290 and 878 additional
gates, respectively (Fig.~\ref{fig:circuit_reuse}d). Relative to the default objective,
the newly incorporated loss produces different predictions for 1,568
and 1,448 of 100,000 admissible inputs after one and four rounds,
respectively, confirming that the extension is functionally distinct
from the default objective.

The complete circuit costs reveal a trade-off between absolute
resource requirements and marginal extension costs (Fig.~\ref{fig:circuit_reuse}e).
For four update rounds, the fixed-slot architecture requires 4,430
and 4,466 gates for eight and nine objectives, respectively, whereas
whole-catalog recompilation requires 3,542 and 4,420 gates.
Although the fixed-slot architecture does not minimize the absolute
gate count in these configurations, it substantially reduces the
cost of incorporating an additional objective.

Resource decomposition identifies the origin of this reduction
(Fig.~\ref{fig:circuit_reuse}f). Expanding the catalog from eight to nine objectives
increases the descriptor loading and unloading cost from 220 to
256 gates, while the shared training and output operations remain
unchanged. The resulting 36-gate increment agrees with the
structural extension cost derived in Methods.

These results demonstrate that separating objective-specific numerical
information from reusable conditional computations enables low-cost
objective extension. Provided that the address capacity, descriptor
precision and shared update structure remain unchanged, compatible
objectives can be incorporated by modifying the descriptor-loading
operator without reconstructing the training circuit.

\subsection{Coherent prediction and workspace recovery}
\label{sec:results_coherent}

Programmable quantum optimization requires not only objective
selection and computational reuse but also coherence preservation
across objective branches. We examine this property through ideal
two-branch interference simulations using a synthetic rating matrix
and a local rating matrix extracted from MovieLens 100K.

\begin{figure*}[t]
	\centering
	\includegraphics[width=\textwidth]{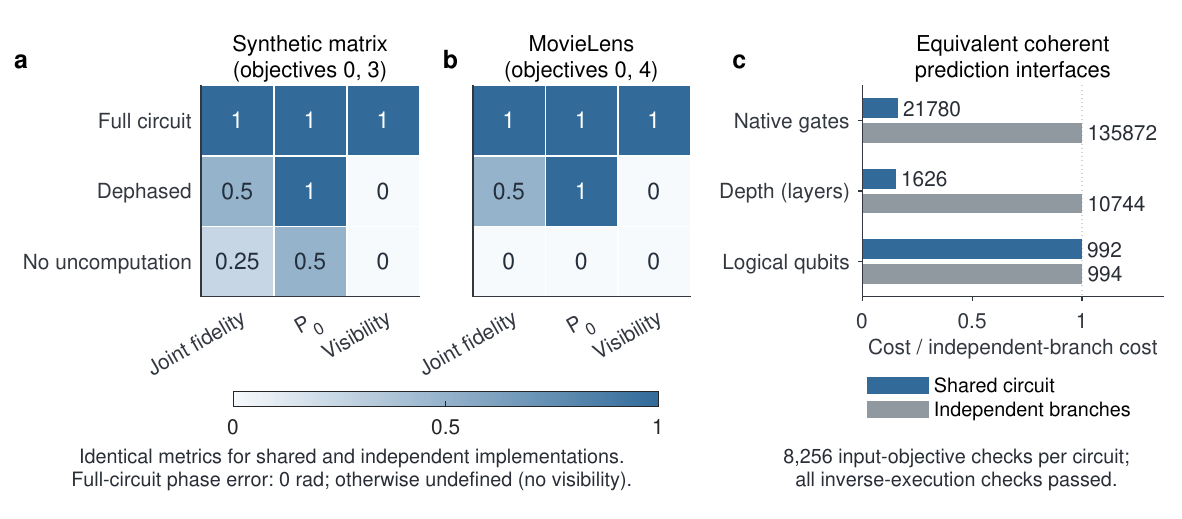}
\caption{\textbf{Coherent prediction and workspace recovery across learning objectives.}
	\textbf{a,b,} Ideal two-branch interference simulations
	for a synthetic rating matrix with objective addresses
	$(0,3)$ (\textbf{a}) and a local MovieLens 100K rating
	matrix with objective addresses $(0,4)$ (\textbf{b}).
	Joint fidelity ($F$), workspace-zero probability ($P_0$)
	and interference visibility are evaluated under three
	configurations: the full circuit, objective-register
	dephasing and omission of uncomputation.
	Here, $F$ measures the fidelity with respect to the ideal
	phase-marked state with a clean workspace, and $P_0$
	denotes the probability of restoring all workspace qubits
	to zero.
	The shared and independent-branch implementations yield
	identical values for these metrics.
	The full circuit achieves zero phase error, whereas
	phase errors are undefined for the two ablation
	configurations owing to zero interference visibility.
	\textbf{c,} Native logical gate counts, circuit depths and
	logical qubit counts for the shared circuit and independent
	objective branches under equivalent coherent prediction
	and workspace restoration requirements.
	Each resource metric is normalized to that of the
	independent-branch implementation, with absolute counts
	indicated alongside the bars.
	Both implementations pass all forward and inverse
	execution checks over 8,256 input--objective combinations,
	comprising 32 synthetic and 1,000 local MovieLens 100K
	rating matrices paired with eight rating losses.
	Native logical gate counts comprise $X$, controlled-$X$
	and doubly controlled-$X$ gates.
	All experiments use $2\times3$ rating layouts with four
	alternating update rounds and are conducted on classical
	computers under an ideal logical gate model.}
	\label{fig:coherent_prediction}
\end{figure*}

For each input, two objective addresses associated with different
threshold predictions are prepared in an equal-amplitude superposition.
The prediction-dependent phase is evaluated after four alternating
update rounds. Both the shared and independent-branch implementations
achieve unit joint fidelity, unit probability of recovering the
all-zero workspace state and unit interference visibility, with zero
phase error relative to the ideal phase-marked state (Fig.~\ref{fig:coherent_prediction}a,b).

To distinguish the contributions of coherence preservation and
uncomputation, we introduce two controlled modifications. Dephasing
the objective register reduces the joint fidelity to 0.5 and eliminates
interference visibility, despite preserving unit workspace-zero
probability. Omitting uncomputation reduces the joint fidelity and
workspace-zero probability to 0.25 and 0.5, respectively, for the
synthetic example, and to zero for the MovieLens example. Interference
visibility vanishes in both cases.

These observations distinguish workspace restoration from coherence
preservation. Workspace cleanup alone cannot recover coherence lost
through dephasing, whereas preserving objective coherence without
removing objective-dependent computational information does not
generally realize the intended phase interface.

We further compare the resources of the shared and independent
implementations over 8,256 input--objective combinations, comprising
32 synthetic and 1,000 MovieLens local matrices paired with eight
rating losses. Both implementations reproduce the reference predictions
and pass reverse-execution verification. However, the shared circuit
reduces the native gate count from 135,872 to 21,780 and the circuit
depth from 10,744 to 1,626, corresponding to reductions of 84.0\%
and 84.9\%, respectively. The logical qubit count remains nearly
unchanged, decreasing from 994 to 992 (Fig.~\ref{fig:coherent_prediction}c).

These results establish the compatibility of shared conditional updates
with coherent prediction and workspace restoration under the ideal
logical gate model. The resulting numerical prediction and phase
interfaces enable subsequent quantum computation without intermediate
measurements or classical feedback.

\subsection{Numerical precision and objective capacity}
\label{sec:results_precision}

Finite-precision encoding enables objective-dependent numerical
descriptors to be incorporated into reversible circuits. However,
quantization can alter conditional minimizers and their resulting
predictions. We therefore investigate the relationship between
numerical precision, objective capacity and circuit resources for
the loss-difference and penalty-increment constructions. Supplementary Methods~4 specifies the numerical representation used for each family.

\begin{figure*}[!t]
	\centering
	\includegraphics[width=\textwidth]{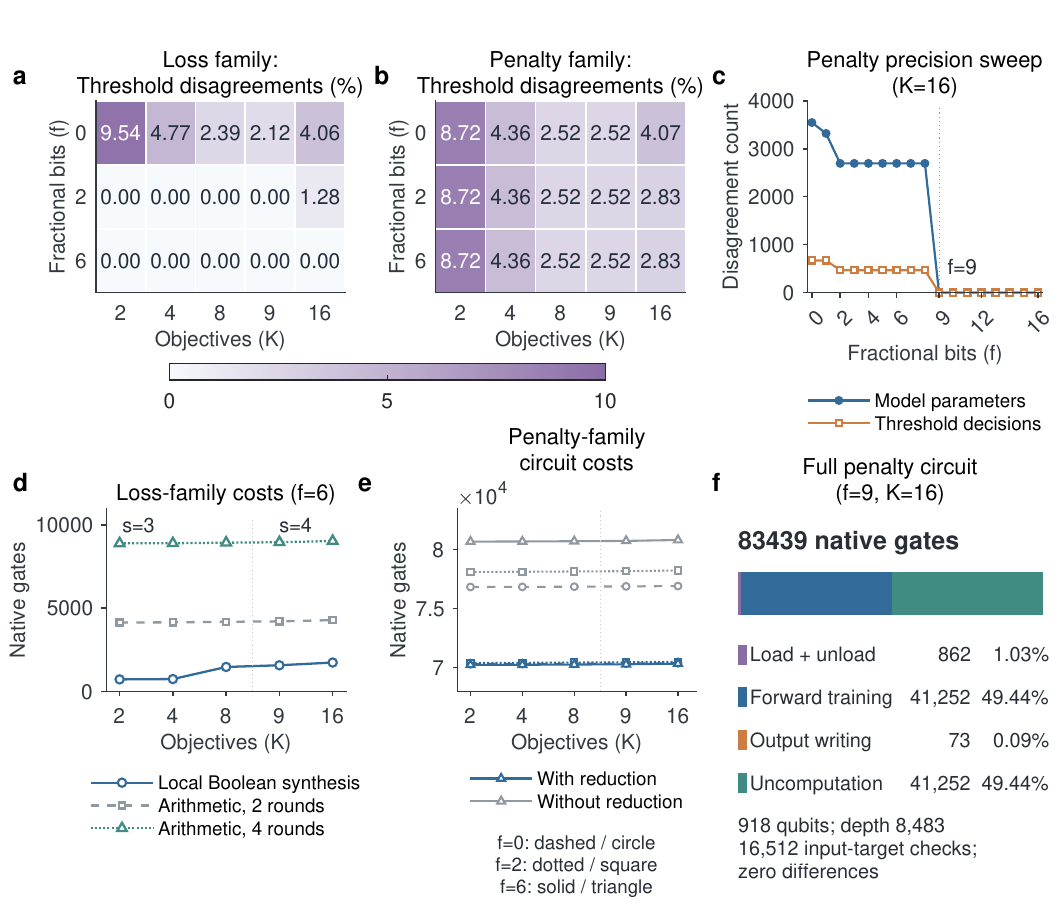}
\caption{\textbf{Numerical precision, objective capacity and circuit costs.}
	\textbf{a,b,} Percentage of threshold decisions differing
	from the reference outputs for the loss-difference
	(\textbf{a}) and penalty-increment (\textbf{b}) objective
	families at different objective counts ($K$) and binary
	fractional precisions ($f$).
	Both heatmaps share a common colour scale.
	\textbf{c,} Model parameter and threshold decision
	disagreements relative to the exact rational reference
	for the penalty family with $K=16$ and $f=0,\ldots,16$.
	Both disagreement counts reach zero at $f=9$ and remain
	zero at higher tested precisions.
	\textbf{d,} Native logical gate counts for local Boolean
	synthesis and equivalent-output reversible arithmetic
	implementations with two and four update rounds
	for the loss family at $f=6$.
	\textbf{e,} Penalty-family circuit costs with and without
	gate-level reduction at $f=0$, 2 and 6, distinguished
	by colours, line styles and markers.
	Vertical dotted lines in \textbf{d,e} indicate the
	transition in objective address width ($s$) from
	three to four qubits.
	\textbf{f,} Gate-count decomposition of the complete
	penalty circuit at $f=9$ and $K=16$ into descriptor
	loading and unloading, forward training, output writing
	and uncomputation.
	Percentages indicate the relative contributions to
	the total gate count.
	Precision evaluations use 32 synthetic and 1,000 local
	MovieLens 100K rating matrices, yielding 16,512
	input--objective combinations at $K=16$.
	Native logical gate counts include $X$, controlled-$X$
	and doubly controlled-$X$ gates.
	All evaluations are conducted under an ideal logical
	gate model on classical computers.}
	\label{fig:precision_capacity}
\end{figure*}

We vary the number of enabled objectives from 2 to 16 and compare
fixed-point updates with high-precision or exact rational reference
updates using 32 synthetic and 1,000 MovieLens local matrices.
For the loss family with 16 objectives, the threshold disagreement
rate decreases from 4.06\% with zero binary fractional bits to
1.28\% with two fractional bits. At six fractional bits, both the
recovered models and threshold predictions agree with the reference
across all 16,512 input--objective combinations (Fig.~\ref{fig:precision_capacity}a).

The penalty family exhibits a different dependence on numerical
precision. Increasing the precision from zero to six fractional
bits reduces the threshold disagreement rate from 4.07\% to 2.83\%
for 16 objectives (Fig.~\ref{fig:precision_capacity}b). The persistence of disagreements across
successive precision levels reflects the sensitivity of adjacent
objective comparisons to the quantization of penalty increments.

A finer precision sweep reveals 468 threshold disagreements and
2,698 model disagreements at precisions ranging from two to eight
fractional bits. Both disagreement counts decrease to zero at nine
fractional bits and remain zero throughout the tested range up to
16 fractional bits (Fig.~\ref{fig:precision_capacity}c). Nine fractional bits therefore
represent the lowest tested precision that reproduces both the
reference models and threshold predictions for the considered penalty
catalog and input set. This transition is specific to the evaluated
configuration and does not establish a universal precision requirement.

We next examine the circuit costs associated with increasing objective
capacity. For the loss family with six fractional bits and 16
objectives, the local subset construction requires 1,736 native
logical gates, compared with 4,282 and 9,030 gates for equivalent-output
reversible arithmetic implementations using two and four update rounds,
respectively (Fig.~\ref{fig:precision_capacity}d). The two-round arithmetic implementation
exploits the same finite-domain convergence certificate, allowing
the resource savings from local Boolean synthesis to be distinguished
from those associated with reducing the number of update rounds.

For the penalty family, we isolate the contribution of gate-level
reduction by enabling or disabling the cancellation of commuting
self-inverse gates within the same dual-block circuit. At six
fractional bits and 16 objectives, the gate count decreases from
80,809 to 70,353 without changing the logical qubit count (Fig.~\ref{fig:precision_capacity}e).
The resulting reduction of 12.9\% quantifies the effect of circuit
simplification rather than the benefit of sharing relative to
independently compiled penalty branches.

To characterize the full resource cost of reproducing the exact
rational penalty reference, we compile the configuration with nine
fractional bits and 16 objectives. The resulting circuit comprises
83,439 native logical gates, 918 logical qubits and 8,483 layers.
Descriptor loading and unloading account for 862 gates, forward
training for 41,252, model and prediction output for 73, and reverse
cleanup for 41,252 (Fig.~\ref{fig:precision_capacity}f). All 16,512 evaluated input--objective
combinations reproduce the reference outputs and satisfy the
workspace cleanup requirements.

The lowest held-out error need not coincide with exact recovery of the reference model (Supplementary Methods~6).

Collectively, these results characterize the trade-off between numerical
precision, objective capacity and reversible circuit cost. They indicate
that precision requirements depend on the numerical structure of the
conditional updates and the prescribed output specification, rather
than solely on held-out prediction performance.

\subsection{Rating prediction on public datasets}
\label{sec:results_rating}

To assess the applicability of dual-block learning beyond small
finite-domain problems, we evaluate the ordinal rating model on
MovieLens 100K and FilmTrust. The proposed model integrates
ordinal bias--scale estimation, spectral representations and
neighborhood-based residual correction. Six reference predictors
are considered: shrinkage rank-four factorization, unshrunk
rank-four factorization and sequentially tuned rank-four
factorization, drawing on latent factor models
\cite{alshbanat2025survey}; a bias-only model and a sequentially
tuned bias model, following bias-based collaborative filtering
\cite{munson2025introduction}; and an ordinal spectral model
that combines spectral representations for recommendation
\cite{10.1145/3872170} with binary threshold decomposition.
These predictors are study-specific implementations constructed
from the corresponding methodological principles rather than
exact replications of the cited models.

\begin{table*}[!htbp]
	\centering
	\caption{Rating prediction on two public datasets}
	\label{tab:rating_prediction}
	\small
	\setlength{\tabcolsep}{2pt}
	\renewcommand{\arraystretch}{1.35}
	\renewcommand{\tabularxcolumn}[1]{m{#1}}

	\begin{tabularx}{\linewidth}{
			@{}
			>{\raggedright\arraybackslash}m{0.19\linewidth}
			*{7}{>{\centering\arraybackslash}X}
			@{}
		}
		\toprule
		\textbf{Dataset / Metric}
		& \textbf{Shrink.}\newline\textbf{R4}
		& \textbf{Bias}
		& \textbf{Unshr.}\newline\textbf{R4}
		& \textbf{Seq.}\newline\textbf{bias}
		& \textbf{Seq.}\newline\textbf{R4}
		& \textbf{Ord.}\newline\textbf{spec.}
		& \textbf{Ours} \\
		\midrule

		MovieLens 100K\newline
		(RMSE $\downarrow$)
		& 0.9211
		& 0.9392
		& 0.9218
		& 0.9370
		& 0.9218
		& 0.8987
		& \textbf{0.8953} \\

		MovieLens 100K\newline
		(MAE $\downarrow$)
		& 0.7232
		& 0.7394
		& 0.7231
		& 0.7405
		& 0.7231
		& 0.6999
		& \textbf{0.6959} \\

		\midrule

		FilmTrust\newline
		(RMSE $\downarrow$)
		& 1.0341
		& 1.0483
		& 1.0421
		& 1.0418
		& 1.0421
		& 1.0263
		& \textbf{1.0221} \\

		FilmTrust\newline
		(MAE $\downarrow$)
		& 0.8034
		& 0.8091
		& 0.8038
		& 0.8220
		& 0.8038
		& 0.7947
		& \textbf{0.7860} \\
		\bottomrule
	\end{tabularx}

	\vspace{2mm}
	\begin{minipage}{\linewidth}
		\footnotesize
		Results are reported for the original data splits,
		comprising 19,963 MovieLens 100K and 6,870 FilmTrust
		test ratings. All models are evaluated on identical
		splits within each dataset, with hyperparameters
		selected on the validation set. FilmTrust ratings
		are mapped to five ordinal levels.
		Shrink. R4, shrinkage rank-four factorization;
		Bias, bias-only model;
		Unshr. R4, unshrunk rank-four factorization;
		Seq. bias, sequentially tuned bias model;
		Seq. R4, sequentially tuned rank-four factorization;
		Ord. spec., ordinal spectral model;
		Ours, dual-block fusion.
		RMSE, root mean squared error;
		MAE, mean absolute error.
		Bold values indicate the lowest errors based on
		unrounded values, not statistical significance.
		All models are trained classically, and only the
		proposed fusion readout is verified using a
		reversible circuit.
	\end{minipage}
\end{table*}

Table~\ref{tab:rating_prediction} summarizes the predictive
performance on the original data splits, comprising 19,963 and
6,870 held-out ratings for MovieLens 100K and FilmTrust,
respectively. On MovieLens 100K, the proposed model achieves
a root mean squared error (RMSE) of 0.8953 and a mean absolute
error (MAE) of 0.6959, compared with 0.8987 and 0.6999 for the
ordinal spectral reference. On FilmTrust, the corresponding
errors decrease from 1.0263 and 0.7947 to 1.0221 and 0.7860.
The proposed model also achieves the lowest RMSE and MAE
among the evaluated predictors across four additional splits
of each dataset.

To quantify uncertainty in the observed improvements, we
perform paired bootstrap resampling at the user level with
5,000 replicates. On the original MovieLens split, the
reductions in RMSE and MAE relative to the best reference
predictor for each metric are 0.003380 (95\% confidence
interval (CI), 0.001505--0.005276) and 0.003932 (95\% CI,
0.002267--0.005694), respectively. On FilmTrust, the
corresponding reductions are 0.004170 (95\% CI,
0.001593--0.006700) and 0.008672 (95\% CI, 0.006263--0.011008).
Although the point estimates consistently favor the proposed
model, the improvements are modest, and several confidence
intervals for the additional splits include zero. These
intervals are not adjusted for multiple comparisons.
The results therefore indicate consistent reductions in
prediction error across the evaluated splits, without
establishing statistically significant improvements in
every configuration.

To evaluate the reversible prediction interface independently
of classical model fitting, we compile the fixed-point rating
fusion operation and verify its outputs over 69,664 held-out
ratings and 900 additional boundary cases. All 70,564 cases
agree exactly with an independent classical fixed-point
implementation under identical rounding rules, with successful
workspace restoration. The complete fusion circuit requires
11,586 native logical gates and 786 logical qubits, demonstrating
the numerical correctness of the reversible prediction interface
under the prescribed fixed-point representation.

We further examine complete reversible training on small rating
graphs. For $2\times2$ graphs, implementations with two and
twelve alternating update rounds reproduce the reference
parameters and predictions in all 500 evaluated cases per
configuration. For $6\times6$ graphs with twelve update rounds,
all 88 evaluated cases also agree with the independent
fixed-point reference. The latter circuit requires 89,144,475
native logical gates and 287,848 logical qubits, revealing the
substantial resource requirements of explicitly reversible
fixed-point training as the problem size and number of updates
increase.

These experiments distinguish the predictive utility of the
dual-block rating model from the correctness and resource
requirements of its reversible implementation. On the full
public datasets, model fitting, spectral decomposition and
neighborhood construction are performed classically, with only
the rating fusion operation compiled into a reversible circuit.
Complete reversible training is verified separately on small
rating graphs. Consequently, the observed predictive improvements
are attributable to the learning model rather than quantum
execution, while the circuit experiments characterize the
feasibility and resource costs of its reversible realization.

In a separate classical experiment, we investigate certified
threshold decisions under partial label access on ring graphs
with 6, 8 and 10 nodes. Both adaptive and fixed-order access
yield error-free decisions across all admissible label
assignments. Adaptive selection reduces expected label reads
by up to 24.7\% on the six-node ring under heterogeneous label
probabilities, whereas both strategies require the same
expected number of reads under independent fair labels.
These results characterize online data-access requirements
separately from offline policy construction costs
(Supplementary Methods~7 and Supplementary Fig.~3).

\section{Methods}
\label{sec:methods}

\begin{figure}[H]
	\centering
	\includegraphics[width=\textwidth]{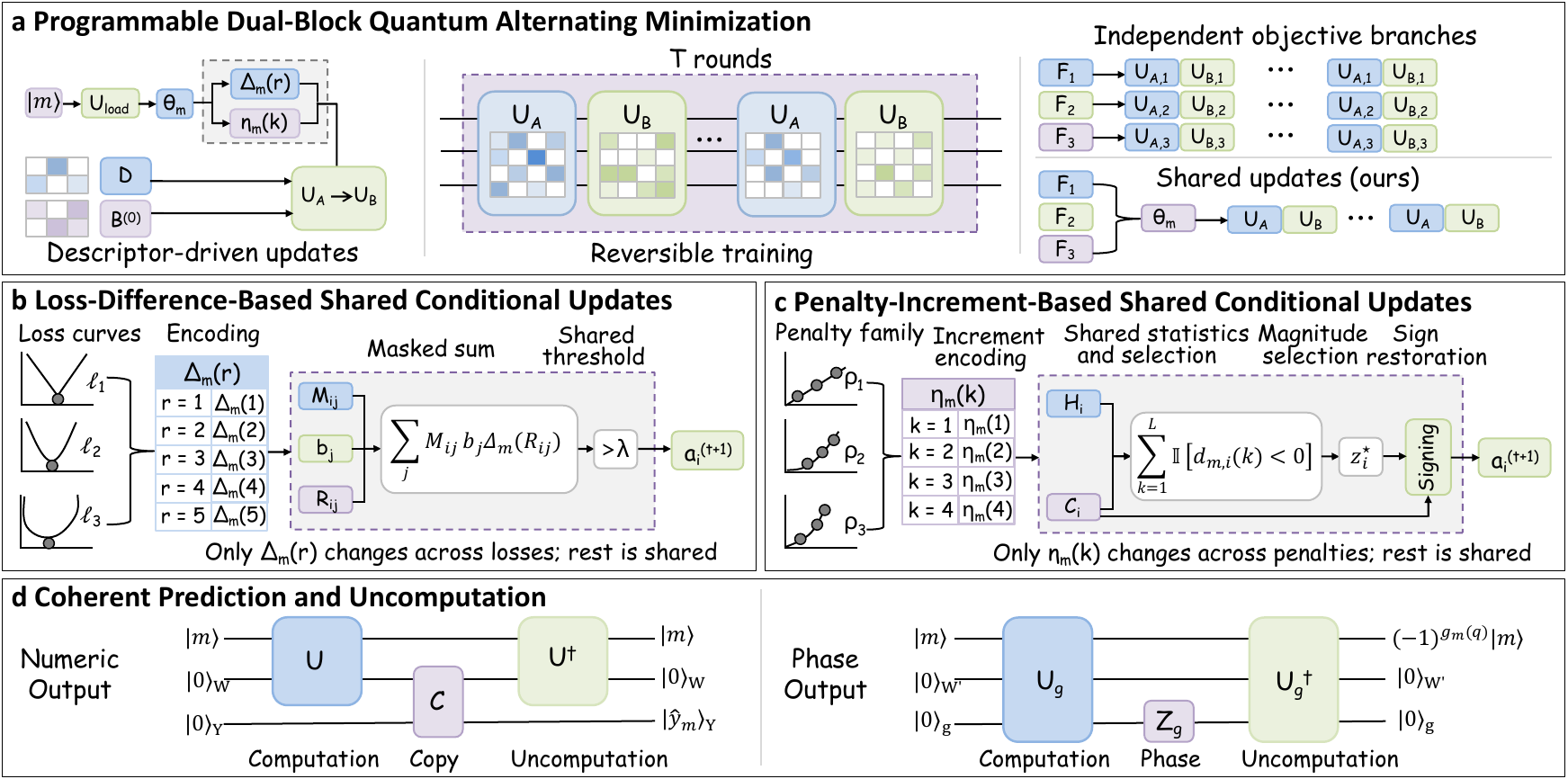}
\caption{\textbf{Architecture of programmable dual-block quantum alternating minimization.}
	\textbf{a,} Descriptor-driven optimization and reversible training.
	The objective register $\lvert m\rangle$ selects the numerical
	descriptor $\boldsymbol{\theta}_m$ through $U_{\mathrm{load}}$.
	Given the descriptor, training data $\mathcal{D}$ and initial
	parameter block $\mathbf{B}^{(0)}$, reversible operators $U_{\mathrm{A}}$
	and $U_{\mathrm{B}}$ alternately update the two parameter blocks over $T$
	rounds, sharing computational structures across compatible
	objectives within each family.
	\textbf{b,} Loss-difference-based shared conditional updates.
	Each loss $\ell_m$ is encoded by five differences
	$\Delta_m(r)=\ell_m(r-2)-\ell_m(r-4)$, where
	$r\in\{1,2,3,4,5\}$.
	A shared circuit updates binary parameters by testing whether
	the masked weighted sum exceeds the regularization threshold
	$\lambda$.
	\textbf{c,} Penalty-increment-based shared conditional updates.
	Each penalty $\rho_m$ is encoded by adjacent increments
	$\eta_m(k)=\rho_m(k)-\rho_m(k-1)$.
	The shared statistics $H_i$ and $C_i$, together with
	$\eta_m(k)$, determine the adjacent objective difference
	$d_{m,i}(k)=(2k-1)H_i+\eta_m(k)-2|C_i|$.
	For nonnegative and nondecreasing penalty increments, the
	smallest minimizing magnitude $z_i^\star$ is obtained by
	counting strictly negative differences, with sign restoration
	given by $a_i^{(t+1)}=(-1)^{\mathbb{I}[C_i<0]}z_i^\star$.
	\textbf{d,} Coherent prediction and uncomputation.
	The numerical interface $U^\dagger C U$ integrates objective
	loading, training, prediction, bitwise XOR copying to the
	output register $\mathrm{Y}$ and restoration of the workspace
	$\mathrm{W}$.
	The phase interface $U_g^\dagger Z_g U_g$ encodes the threshold
	decision $g_m(q)=\mathbb{I}[\widehat{y}_m\geq\tau]$
	as a conditional phase while restoring the workspace.
	Both interfaces preserve coherence across objective branches
	without intermediate measurements or classical feedback.
	Unchanged data, initialization and query registers are omitted
	in \textbf{d} for clarity.}
	\label{fig:method_framework}
\end{figure}

We first formulate the programmable dual-block quantum alternating minimization framework and derive two shared
conditional update mechanisms based on loss differences and penalty increments. We then present the coherent prediction and uncomputation procedures, followed by circuit synthesis and resource accounting. Figure~\ref{fig:method_framework} illustrates the computational architecture and its key components.

\subsection{Programmable dual-block quantum alternating minimization}
\label{sec:methods_framework}

Let $\mathcal{D}$ denote the training data, and let $\mathbf{A}\in\mathcal{G}_{\mathrm{A}}$ and $\mathbf{B}\in\mathcal{G}_{\mathrm{B}}$ denote two parameter blocks, where $\mathcal{G}_{\mathrm{A}}$ and $\mathcal{G}_{\mathrm{B}}$ are finite sets of admissible parameter values. An objective index $m$ specifies the loss function, regularizer and associated parameters. The corresponding learning objective is defined as
\begin{equation}
	F_m(\mathbf{A},\mathbf{B};\mathcal{D})
	=\mathcal{L}_m(\mathbf{A},\mathbf{B};\mathcal{D})
	+\mathcal{R}_m(\mathbf{A},\mathbf{B}),
	\label{eq:learning_objective}
\end{equation}
where $\mathcal{L}_m$ and $\mathcal{R}_m$ denote the loss and regularization terms, respectively. Starting from an initial parameter block $\mathbf{B}^{(0)}$, alternating minimization sequentially optimizes each parameter block while holding the other fixed:
\begin{align}
	\mathbf{A}^{(t+1)}
	&=\operatorname*{arg\,min}_{\mathbf{A}\in\mathcal{G}_{\mathrm{A}}}
	F_m(\mathbf{A},\mathbf{B}^{(t)};\mathcal{D}),
	\label{eq:update_a}\\
	\mathbf{B}^{(t+1)}
	&=\operatorname*{arg\,min}_{\mathbf{B}\in\mathcal{G}_{\mathrm{B}}}
	F_m(\mathbf{A}^{(t+1)},\mathbf{B};\mathcal{D}).
	\label{eq:update_b}
\end{align}

Deterministic tie-breaking rules ensure a unique selection of each conditional minimizer. The updates are performed for a prescribed number of rounds $T$. For nonconvex objectives, the resulting model may depend on the initialization and update budget, and global optimality is not assumed. When multiple fixed initializations are considered, the terminal model with the lowest objective value is selected, with ties resolved according to the parameter indices.

To enable programmable objective selection, the circuit comprises registers for training data, objective addresses, numerical descriptors, model parameters, intermediate computations and outputs. Let $s$ denote the number of qubits in the objective address register and $K\leq 2^s$ the number of encoded objectives. The loading operator $U_{\mathrm{load}}$ associates each objective address $m$ with its numerical descriptor $\boldsymbol{\theta}_m$:
\begin{equation}
	U_{\mathrm{load}}\lvert m\rangle
	\lvert 0\rangle_{\mathrm{P}}
	=
	\lvert m\rangle
	\lvert\boldsymbol{\theta}_m\rangle_{\mathrm{P}},
	\label{eq:objective_loading}
\end{equation}
where $\mathrm{P}$ denotes the descriptor register. Unassigned addresses select a predefined default objective. Within a compatible objective family, the numerical descriptor contains the objective-specific information required for conditional minimization, whereas statistic evaluation, arithmetic operations, comparisons and parameter writing are implemented through shared computational structures (Fig.~\ref{fig:method_framework}a).

Let $g_{\mathrm{A}}$ and $g_{\mathrm{B}}$ denote the conditional update functions corresponding to Eqs.~\eqref{eq:update_a} and \eqref{eq:update_b}, respectively. Their reversible implementations are defined by
\begin{equation}
	U_{\mathrm{upd},g}
	\lvert\mathbf{x}\rangle
	\lvert\mathbf{z}\rangle
	=
	\lvert\mathbf{x}\rangle
	\lvert\mathbf{z}\oplus g(\mathbf{x})\rangle,
	\ g\in\{g_{\mathrm{A}},g_{\mathrm{B}}\},
	\label{eq:reversible_update}
\end{equation}
where $\mathbf{x}$ encodes the current parameters, training data and objective descriptor, $\mathbf{z}$ denotes the binary output register, and $\oplus$ denotes bitwise exclusive OR (XOR). The corresponding reversible update operators are denoted by $U_{\mathrm{A}}$ and $U_{\mathrm{B}}$. Each update writes the new parameter values into fresh registers while preserving the information required for subsequent uncomputation. Sequential application of these operators realizes the prescribed alternating minimization procedure without intermediate measurements or classical optimizer feedback.

\paragraph{Sufficient conditions for cross-objective circuit reuse.}
Consider a family of learning objectives $\{F_m\}_{m=1}^{K}$ defined over common finite parameter domains. Cross-objective circuit reuse is possible when the conditional minimizers admit the representations
\begin{align}
	\operatorname*{arg\,min}_{\mathbf{A}\in\mathcal{G}_{\mathrm{A}}}
	F_m(\mathbf{A},\mathbf{B};\mathcal{D})
	&=
	h_{\mathrm{A}}(\mathcal{D},\mathbf{B};\boldsymbol{\theta}_m),
	\label{eq:shared_update_condition_a}\\
	\operatorname*{arg\,min}_{\mathbf{B}\in\mathcal{G}_{\mathrm{B}}}
	F_m(\mathbf{A},\mathbf{B};\mathcal{D})
	&=
	h_{\mathrm{B}}(\mathcal{D},\mathbf{A};\boldsymbol{\theta}_m),
	\label{eq:shared_update_condition_b}
\end{align}
where the deterministic functions $h_{\mathrm{A}}$ and $h_{\mathrm{B}}$ share objective-independent computational structures parameterized by $\boldsymbol{\theta}_m$. For fixed-point execution, these functions represent conditional minimization under the corresponding quantized objectives.

Three conditions are sufficient for reusing the conditional update circuits. First, the objectives must admit compatible parameter domains, data representations and conditional update structures. Second, the objective-specific information required for conditional minimization must be expressible through numerical descriptors with a common encoding format and fixed register width. Third, the update functions must admit common reversible implementations with arithmetic ranges, tie-breaking rules and workspace allocations that accommodate all supported objectives. Supplementary Methods~1 gives the reversible construction (Supplementary Equation~(1)).

Under these conditions, an additional compatible objective can be incorporated by modifying only the descriptor-loading operator, provided that the objective address capacity, descriptor format, numerical precision, arithmetic ranges and shared register layout remain unchanged. This reuse extends to the complete training and prediction circuit when the prediction rules and intermediate model-selection operations are also compatible. These conditions establish a structural basis for extending the objective catalog without reconstructing the shared computational circuit.

The complete computational procedure is summarized in Algorithm~\ref{alg:programmable_dual_block}. The forward circuit comprises objective loading, reversible alternating updates, model selection when required, and prediction computation. The prediction is subsequently retained through numerical copying or encoded as a conditional phase, followed by uncomputation of the intermediate computational information. The number of update rounds, initialization schedule and output mode are specified during circuit construction, ensuring that execution does not depend on intermediate measurements or classical feedback.

\begin{algorithm}[!t]
	\caption{Programmable dual-block quantum alternating minimization}
	\label{alg:programmable_dual_block}
	\begin{algorithmic}[1]
		\Require Training data $\mathcal{D}$, objective register $\mathrm{M}$,
		descriptor catalog $\{\boldsymbol{\theta}_m\}_{m=1}^{K}$,
		initializations $\{\mathbf{B}_j^{(0)}\}_{j=1}^{J}$,
		update rounds $T$, query $q$,
		output mode $\mathrm{mode}\in\{\mathrm{numerical},\mathrm{phase}\}$
		and threshold $\tau$ (for phase output).
		\Ensure Coherent numerical prediction or threshold-dependent phase
		with a clean workspace.

		\State Prepare the input state $\lvert\Psi_0\rangle$
		with the prescribed inputs and zero-initialized workspace
		and output registers.
		\State $U\gets U_{\mathrm{load}}$
		\For{$j=1,\ldots,J$}
		\For{$t=0,\ldots,T-1$}
		\State $U\gets U_{\mathrm{A}}^{(j,t)}U$
		\Comment{Write $\mathbf{A}_j^{(t+1)}$}
		\State $U\gets U_{\mathrm{B}}^{(j,t)}U$
		\Comment{Write $\mathbf{B}_j^{(t+1)}$}
		\EndFor
		\EndFor
		\If{$J>1$}
		\State $U\gets U_{\mathrm{sel}}U$
		\Comment{Select the best terminal model}
		\EndIf
		\State $U\gets U_{\mathrm{pred}}U$
		\Comment{Compute $\widehat{y}_m$}
		\If{$\mathrm{mode}=\mathrm{numerical}$}
		\State $U_{\mathrm{out}}\gets U^\dagger C U$
		\Else
		\State $U_g\gets Q_\tau U$
		\State $U_{\mathrm{out}}\gets U_g^\dagger Z_g U_g$
		\EndIf
		\State \Return $U_{\mathrm{out}}\lvert\Psi_0\rangle$
	\end{algorithmic}
\end{algorithm}
\FloatBarrier

\subsection{Loss-difference-based shared conditional updates}
\label{sec:methods_loss}

Consider a rating matrix
$\mathbf{R}\in\{1,2,3,4,5\}^{n\times d}$ and an observation
mask $\mathbf{M}\in\{0,1\}^{n\times d}$, where $M_{ij}=1$
if rating $R_{ij}$ is observed and $M_{ij}=0$ otherwise.
Unobserved entries may take any value in $\{1,2,3,4,5\}$,
as they are excluded from the learning objective by the mask.
The two parameter blocks are binary vectors
$\mathbf{A}=(a_1,\ldots,a_n)^\top\in\{0,1\}^{n}$ and
$\mathbf{B}=(b_1,\ldots,b_d)^\top\in\{0,1\}^{d}$.
We define the predicted rating as $\widehat{R}_{ij}=2+2a_i b_j$
and the regularized learning objective as
\begin{equation}
	F_m=\sum_{i,j}M_{ij}\ell_m(R_{ij}-\widehat{R}_{ij})
	+\lambda\bigl(\sum_i a_i+\sum_j b_j\bigr),
	\label{eq:binary_rating_objective}
\end{equation}
where $\ell_m$ denotes the loss function indexed by $m$, and
$\lambda=1$ is the regularization parameter. The loss catalog
comprises squared, absolute, Huber-type, asymmetric, truncated
squared and additional smooth loss functions.

As the model admits only two candidate predictions, 2 and 4,
the objective-dependent information required for conditional
minimization can be represented by the loss difference
\begin{equation}
	\Delta_m(r)=\ell_m(r-2)-\ell_m(r-4),
	\ r\in\{1,2,3,4,5\}.
	\label{eq:loss_difference}
\end{equation}

This representation reduces each loss function to five numerical
values without requiring explicit loss evaluation during
conditional updates. Accordingly, the objective descriptor is
given by
\begin{equation}
	\boldsymbol{\theta}_m=
	\bigl(\Delta_m(1),\ldots,\Delta_m(5)\bigr).
	\label{eq:loss_descriptor}
\end{equation}

\paragraph{Correctness of loss-difference-based conditional updates.}
The loss-difference representation reduces conditional minimization
to a shared threshold comparison, as formalized in the following
proposition.

\textbf{Proposition 1.}
For binary parameter blocks and a fixed regularization parameter
$\lambda$, the five loss differences in Eq.~\eqref{eq:loss_difference}
are sufficient to determine the exact conditional minimizers of
Eq.~\eqref{eq:binary_rating_objective}. With ties resolved in favor
of zero, the conditional minimizers are given by
\begin{align}
	a_i^{(t+1)}
	&=\mathbb{I}\left[
	\sum_j M_{ij}b_j^{(t)}\Delta_m(R_{ij})>\lambda
	\right],
	\label{eq:loss_update_a}\\
	b_j^{(t+1)}
	&=\mathbb{I}\left[
	\sum_i M_{ij}a_i^{(t+1)}\Delta_m(R_{ij})>\lambda
	\right],
	\label{eq:loss_update_b}
\end{align}
where $\mathbb{I}[\cdot]$ denotes the indicator function.

For either block, fixing the other block separates the objective by coordinate. The change in the objective on switching a coordinate from zero to one is the regularization parameter minus the masked sum of loss differences (Supplementary Methods~1).

All item factors are initialized to 1. Only the five descriptor values depend on the loss (Fig.~\ref{fig:method_framework}b).

\paragraph{Finite-precision representation and error bounds.}
For fixed-point arithmetic with $f$ binary fractional bits,
we represent the loss differences as
$\widetilde{\Delta}_{m,f}(r)=2^{-f}\operatorname{round}(2^f\Delta_m(r))$,
whereas the regularization threshold $\lambda=1$ is represented
exactly. The corresponding integer encoding and threshold
comparison are detailed in Supplementary Methods~4.
The effect of quantization on conditional minimization is
characterized by the following proposition.

\textbf{Proposition 2.}
For a fixed parameter block $\mathbf{B}^{(t)}$, define the
exact and quantized statistics as
\begin{align}
	S_{m,i}^{(t)}
	&=\sum_j M_{ij}b_j^{(t)}\Delta_m(R_{ij}),
	\label{eq:loss_exact_statistic}\\
	\widetilde{S}_{m,i}^{(t)}
	&=\sum_j M_{ij}b_j^{(t)}
	\widetilde{\Delta}_{m,f}(R_{ij}),
	\label{eq:loss_quantized_statistic}
\end{align}
and the number of active observations as
\begin{equation}
	\kappa_i^{(t)}=\sum_j M_{ij}b_j^{(t)}.
	\label{eq:active_observation_degree}
\end{equation}

Under nearest-integer rounding, the accumulated quantization
error satisfies
\begin{equation}
	\left|
	\widetilde{S}_{m,i}^{(t)}-S_{m,i}^{(t)}
	\right|
	\leq \kappa_i^{(t)}2^{-f-1}.
	\label{eq:loss_quantization_error_bound}
\end{equation}

Provided that the integer arithmetic is exact and does not
overflow, the quantized and unquantized conditional updates
coincide whenever
\begin{equation}
	\left|S_{m,i}^{(t)}-\lambda\right|
	>\kappa_i^{(t)}2^{-f-1}.
	\label{eq:loss_precision_condition}
\end{equation}

The bound follows because each active observation contributes
at most $2^{-f-1}$ to the absolute quantization error.
When the decision margin exceeds the accumulated error bound,
quantization preserves the outcome of the threshold comparison
(Supplementary Methods~1).

The same argument applies to the second parameter block.
Starting from identical initializations, the quantized and
unquantized optimization trajectories coincide throughout all
$T$ rounds if the margin condition holds at every comparison
along the unquantized trajectory. Exact threshold ties require
separate consideration of rounding and tie-breaking rules.
Supplementary Methods~2 and Supplementary Fig.~1 detail the
reversible implementations based on arithmetic accumulation,
threshold comparison and local Boolean synthesis.

\subsection{Penalty-increment-based shared conditional updates}
\label{sec:methods_penalty}

To accommodate multiple candidate parameter values and different
regularizers, we consider centered ratings $X_{ij}=R_{ij}-3$
and integer-valued factors $a_i,b_j\in\{-L,\ldots,L\}$,
with $L=4$ in our implementation. The regularized learning
objective is defined as
\begin{equation}
	\begin{split}
		F_m={}&\sum_{i,j}M_{ij}(X_{ij}-a_i b_j)^2
		+\sum_i\rho_m(|a_i|)+\sum_j\rho_m(|b_j|),
	\end{split}
	\label{eq:penalty_objective}
\end{equation}
where $\rho_m$ denotes the magnitude-dependent penalty indexed
by $m$. The penalty catalog comprises linear, quadratic and
piecewise penalty functions.

With $\mathbf{B}$ fixed, we define two statistics:
\begin{equation}
	H_i=\sum_j M_{ij}b_j^2,\
	C_i=\sum_j M_{ij}X_{ij}b_j,
	\label{eq:penalty_statistics}
\end{equation}
whose computation is independent of the penalty function.
For a given magnitude $z=|a_i|$, the term $-2C_i a_i$
is minimized by choosing the sign of $a_i$ to agree with that
of $C_i$ whenever $C_i\neq 0$. Discarding terms independent
of $a_i$ reduces conditional minimization to
\begin{equation}
	\phi_{m,i}(z)=H_i z^2-2|C_i|z+\rho_m(z),
	\ z\in\{0,\ldots,L\}.
	\label{eq:magnitude_objective}
\end{equation}

To separate penalty-specific information from reusable
computations, we define the adjacent penalty increments
\begin{equation}
	\eta_m(k)=\rho_m(k)-\rho_m(k-1),
	\ k=1,\ldots,L.
	\label{eq:penalty_increment}
\end{equation}

The corresponding objective descriptor is
$\boldsymbol{\theta}_m=(\eta_m(1),\ldots,\eta_m(L))$.
The adjacent difference of the conditional objective is
\begin{equation}
	\begin{aligned}
		d_{m,i}(k)&=\phi_{m,i}(k)-\phi_{m,i}(k-1)
		=(2k-1)H_i-2|C_i|+\eta_m(k).
	\end{aligned}
	\label{eq:adjacent_objective_difference}
\end{equation}

\paragraph{Discrete convexity and exact conditional minimization.}
The adjacent-difference representation enables exact conditional
minimization through a sequence of threshold comparisons when
the conditional magnitude objective is discretely convex.

\textbf{Proposition 3.}
Suppose the penalty increments satisfy
$0\leq\eta_m(1)\leq\cdots\leq\eta_m(L)$.
The conditional magnitude objective in
Eq.~\eqref{eq:magnitude_objective} is discretely convex, and
its smallest minimizing magnitude is given by
\begin{equation}
	z_i^\star=\sum_{k=1}^{L}
	\mathbb{I}\left[(2k-1)H_i+\eta_m(k)<2|C_i|\right].
	\label{eq:penalty_magnitude}
\end{equation}

The corresponding canonical conditional minimizer is
\begin{equation}
	a_i^\star=\begin{cases}
		z_i^\star, & C_i\geq 0,\\
		-z_i^\star, & C_i<0.
	\end{cases}
	\label{eq:penalty_sign}
\end{equation}

The collection of these coordinate-wise minimizers constitutes
an exact conditional minimizer of the entire parameter block.

Under the stated conditions, the adjacent objective differences
are nondecreasing, and the number of strictly negative
differences determines the smallest minimizing magnitude.
The sign of the minimizer is subsequently recovered from
$C_i$. A complete proof is provided in Supplementary Methods~1.

Starting with all item factors initialized to 1, the first
parameter block is updated by setting $a_i^{(t+1)}=a_i^\star$
using statistics computed from $\mathbf{B}^{(t)}$.
The second block is updated analogously using
$\mathbf{A}^{(t+1)}$. This construction guarantees exact
minimization of each parameter block conditional on the other,
while enabling the reuse of statistic evaluation, threshold
comparison and sign restoration across compatible penalties (Fig.~\ref{fig:method_framework}c).

\paragraph{Finite-precision representation and exactness guarantee.}
For fixed-point arithmetic with $f$ binary fractional bits,
we round $2^f\eta_m(k)$ to the nearest integer, with half-integer
values rounded upward. This operation preserves the nonnegativity
and nondecreasing order of the penalty increments
(Supplementary Methods~4). The following proposition establishes
a sufficient precision condition for preserving exact
conditional minimizers.

\textbf{Proposition 4.}
Under the conditions of Proposition~3, suppose the penalty
increments have a common positive integer denominator $Q$,
such that $\eta_m(k)\in Q^{-1}\mathbb{Z}$.
Assume integer-valued centered ratings and parameter factors,
exact integer statistics, nearest-integer rounding of the
increments and sufficient register widths. If
\begin{equation}
	2^{-f-1}<Q^{-1},
	\label{eq:penalty_precision_condition}
\end{equation}
then every quantized conditional update coincides with its
exact rational counterpart under the same tie-breaking rule,
including at exact objective ties. For the penalty catalog
considered here, $Q=1000$, and hence $f\geq 9$ is sufficient.

The guarantee follows from the fact that every nonzero adjacent
objective difference has magnitude at least $Q^{-1}$, whereas
the quantization error is bounded by $2^{-f-1}$.
At an exact tie, the corresponding penalty increment is an
integer and is therefore represented exactly. A complete proof
is provided in Supplementary Methods~1, and the reversible
comparison and sign-writing circuits are detailed in
Supplementary Methods~2 and Supplementary Fig.~2.

Starting from identical initial factors, the equality of
successive conditional updates ensures that the quantized and
exact rational optimization trajectories coincide throughout
all $T$ rounds. The nine-bit fractional precision guarantee
is specific to the penalty catalog considered here.

Given the resulting parameter factors, the predicted rating
is computed as
$\widehat{R}_{ij}=\operatorname{clip}_{[1,5]}(3+a_i b_j)$,
where the clipping operator restricts the prediction to the
valid rating interval. For integer-valued factors, the threshold
condition $\widehat{R}_{ij}\geq 4$ is equivalent to $a_i b_j>0$.

\subsection{Coherent prediction and uncomputation}
\label{sec:methods_coherent}

Let $U$ denote the reversible operator that performs objective
loading, dual-block updates, model selection when required and
prediction computation. When the objective register is prepared
in a normalized superposition $\sum_m\alpha_m\lvert m\rangle$,
with $\sum_m|\alpha_m|^2=1$, the linearity of quantum operations
enables coherent execution across objective branches.

Let $\widehat{y}_m$ denote the encoded prediction associated
with objective $m$ for a specified query $q$. To retain the
prediction while removing intermediate computational information,
we construct the numerical interface $U^\dagger C U$ using
a compute--copy--uncompute procedure. Omitting the unchanged
data, initialization and query registers, this interface
realizes the mapping
\begin{equation}
	\begin{aligned}
		\sum_m\alpha_m\lvert m\rangle
		\lvert 0\rangle_{\mathrm{W}}
		\lvert 0\rangle_{\mathrm{Y}}
		\longmapsto
		\sum_m\alpha_m\lvert m\rangle
		\lvert 0\rangle_{\mathrm{W}}
		\lvert\widehat{y}_m\rangle_{\mathrm{Y}},
	\end{aligned}
	\label{eq:coherent_prediction}
\end{equation}
where $\mathrm{W}$ and $\mathrm{Y}$ denote the workspace and
output registers, respectively. The forward operator $U$
computes the prediction, and the bitwise XOR operator $C$
transfers its computational-basis encoding to the independently
initialized output register $\mathrm{Y}$. The inverse operator
$U^\dagger$ then restores the workspace to its initial state
without acting on $\mathrm{Y}$, thereby preserving the retained
prediction (Fig.~\ref{fig:method_framework}d).

When only a threshold decision is required, the prediction
need not be retained in a numerical output register.
Instead, the decision can be encoded as a conditional phase.
We define the threshold decision function as
$g_m(q)=\mathbb{I}[\widehat{y}_m\geq\tau]$,
where $\tau$ denotes the decision threshold.
Let $U_g=Q_\tau U$, where $Q_\tau$ reversibly computes
$g_m(q)$ into a zero-initialized decision qubit, and let
$Z_g$ denote a Pauli-$Z$ gate acting exclusively on this qubit.
The resulting phase oracle is defined as
\begin{equation}
	O_\tau=U_g^\dagger Z_g U_g,
	\label{eq:phase_oracle}
\end{equation}
which realizes the transformation
\begin{equation}
	\begin{aligned}
		O_\tau\sum_m\alpha_m\lvert m\rangle
		\lvert 0\rangle_{\mathrm{W}}
		=
		\sum_m(-1)^{g_m(q)}\alpha_m\lvert m\rangle
		\lvert 0\rangle_{\mathrm{W}}.
	\end{aligned}
	\label{eq:coherent_phase}
\end{equation}

Here, the workspace $\mathrm{W}$ includes the decision qubit
and any auxiliary registers required for threshold comparison.
The phase-marking operation assigns a prediction-dependent
phase to each objective branch, while $U_g^\dagger$ restores
the entire workspace to its initial state.

Together, the numerical and phase interfaces enable coherent
access to objective-dependent predictions without intermediate
measurements or classical feedback. The former retains the
encoded numerical predictions in a separate output register,
whereas the latter marks threshold decisions through
branch-dependent phases.

\paragraph{Correctness of coherent prediction and uncomputation.}
The following proposition establishes the correctness of both
output interfaces and guarantees workspace restoration under
coherent execution.

\textbf{Proposition 5.}
Suppose that the forward operator $U$ reversibly computes
the deterministic finite-precision prediction
$\widehat{y}_m$ for each objective address $m$.
Then the numerical interface $U^\dagger C U$ and the phase
interface $U_g^\dagger Z_g U_g$ realize the mappings in
Eqs.~\eqref{eq:coherent_prediction} and
\eqref{eq:coherent_phase}, respectively, for any normalized
superposition of objective addresses, with all workspace
registers restored to their initial states.

For each computational-basis branch, inverse computation
restores the workspace while preserving either the copied
numerical prediction or the encoded phase. By linearity,
this property extends to arbitrary superpositions of
objective addresses. A complete proof is provided in
Supplementary Methods~1.

This result establishes the correctness of both interfaces
with respect to the encoded finite-precision predictions,
independently of the global optimality of the learned
parameters.

\subsection{Circuit synthesis and resource accounting}
\label{sec:methods_resources}

We characterize the logical resources of the complete reversible
learning and prediction procedure, including descriptor loading,
conditional updates, output delivery and uncomputation.

Let $N_{\mathrm{pos}}$ be the number of candidate rating positions processed per block update, $w_{\ell}$ the signed loss-accumulator width, $w$ the common arithmetic width for the penalty construction and $w_z=\lceil\log_2(L+1)\rceil$ the factor magnitude width. The respective per-round gate-count bounds are
\[
\begin{aligned}
G_{\mathrm{round}}^{\mathrm{loss}}
&=O\bigl(N_{\mathrm{pos}}w_{\ell}^3+(n+d)w_{\ell}^2\bigr),\\
G_{\mathrm{round}}^{\mathrm{pen}}
&=O\bigl((N_{\mathrm{pos}}+(n+d)L)w(1+w_z)\bigr).
\end{aligned}
\]

Supplementary Methods~3 derives these bounds and gives the register allocation, gate decomposition and reduction rules.

For $J$ initializations and $T$ rounds the forward update cost is $O(JT G_{\mathrm{round}})$, with model selection and prediction counted separately.

\paragraph{Complete interfaces and extension overhead.}
For a fixed descriptor-slot architecture, let $L_{\mathrm{K}}$ denote the loading operator for $K$ objectives, $V$ the
shared training and prediction circuit, including model selection
when required, and $C$ the output-copy operation.
The complete numerical prediction interface is
\begin{equation}
	U_{\mathrm{K}}=L_{\mathrm{K}}^\dagger V^\dagger C V L_{\mathrm{K}}.
	\label{eq:complete_interface}
\end{equation}

Before circuit-wide gate reductions, the native logical gate
count is $G(U_{\mathrm{K}})=2G(L_{\mathrm{K}})+2G(V)+G(C)$. Copying a $b_y$-bit
prediction into a separate output register requires $b_y$ CX
gates in the direct bitwise-XOR implementation. For the phase
interface, reversible threshold computation and its inverse
are additionally required, together with the single marking
gate $Z_g$ instead of the numerical copy operation.

Provided that the objective address capacity, descriptor
format and precision, shared computational circuit, initialization
schedule and output interface remain unchanged, the structural
gate overhead associated with incorporating an additional
compatible objective is
\begin{equation}
	\Delta G_{\mathrm{struct}}
	=2\left[G(L_{\mathrm{K}+1})-G(L_{\mathrm{K}})\right].
	\label{eq:extension_overhead}
\end{equation}

Thus, under these conditions, the extension overhead before
global gate reductions is determined solely by the change in
the descriptor-loading operator. Its independence from the
shared training circuit does not imply that the overhead is
universally constant: increasing address capacity or descriptor
width, changing the default objective, or modifying the shared
arithmetic may alter the resource scaling. The actual compiled
overhead can differ from the structural estimate because of
logic decomposition and circuit-wide gate reduction.

\paragraph{Resource metrics and logical validation.}
For reversible Boolean circuits, we report the native logical
gate count $G=N_{\mathrm{X}}+N_{\mathrm{CX}}+N_{\mathrm{CCX}}$, the total
number of allocated logical qubits and the circuit depth.
Phase-marking gates are counted separately.
All resource metrics are evaluated at the logical circuit
level, excluding hardware-specific routing, error correction
and physical gate execution times
(Supplementary Methods~3).

To verify circuit correctness, we replay the reversible gate
sequences on computational-basis inputs and compare the
resulting model parameters, predictions and workspace states
with their reference values. For phase interfaces, we further
track branch-dependent phase signs and verify workspace
restoration through inverse execution. Together, these checks
establish the correctness of the coherent mappings over the
validated input domain under the ideal logical gate model,
assuming exact implementation of the underlying reversible
gates. All circuit validation is performed on classical
computers, without execution on physical quantum hardware.

\subsection{Learning tasks and rating prediction}
\label{sec:methods_tasks}

We assess the proposed framework through representative
finite-domain learning tasks and rating prediction experiments
on public datasets.

\paragraph{Finite-domain learning tasks.}
We evaluate the programmable framework on Lasso regression,
linear support vector machine (SVM) classification, two-center
clustering and rank-one matrix reconstruction. The corresponding
learning objectives are
\begin{align}
	F_{\mathrm{reg}}
	&=\frac{1}{2N}\sum_i(ax_i+b-y_i)^2+\frac{|a|}{8},
	\label{eq:task_regression}\\
	F_{\mathrm{svm}}
	&=\frac{1}{N}\sum_i\max\{0,1-c_i(ax_i+b)\}
	+\frac{a^2}{8},
	\label{eq:task_svm}\\
	F_{\mathrm{clu}}
	&=\frac{1}{N}\sum_i\min\{(y_i-a)^2,(y_i-b)^2\},
	\label{eq:task_clustering}\\
	F_{\mathrm{rec}}
	&=\lVert\mathbf{R}-\mathbf{A}\mathbf{B}^{\top}\rVert_{\mathrm{F}}^2,
	\label{eq:task_reconstruction}
\end{align}
where $N=4$ for the sample-based objectives and
$c_i=2\mathbb{I}[y_i>0]-1$ for classification.

For the first three tasks, the scalar parameters belong to
$\{-2,-1.5,\ldots,1.5,2\}$, whereas the rank-one factors
belong to $\{-1,0,1\}^{2}$. Each parameter block contains
nine candidates, indexed from 0 to 8 in ascending scalar or
lexicographic vector order. The objectives in
Eqs.~\eqref{eq:task_regression}--\eqref{eq:task_reconstruction}
are multiplied by 32, 32, 32 and 16, respectively, to obtain
integer scores without changing the ordering of candidate models.
For each task, let $E_m(a,b)$ denote the resulting integer
score for candidate indices $a$ and $b$. We use seven fixed
initializations of the second block (indices 2--8), with two
complete alternating update rounds per initialization.
The canonical model is selected by minimizing the terminal
score, with ties resolved lexicographically by the two parameter
indices. A task register selects the corresponding objective
and prediction rules, whereas finite-domain conditional selection
and reversible output mechanisms are shared across tasks.

\paragraph{Evaluation protocol and reference solvers.}
We compare the recovered model with the exact optimum on all 4,096 admissible training inputs per task. Predictive assessment uses the expanded panel of 32 held-out instances per task (Supplementary Methods~5).

Two deterministic reference solvers are used. The classical
alternating solver executes the same conditional minimization,
initialization schedule, update count and tie-breaking rule as the
reversible implementation. The exact direct solver enumerates all
$9\times9$ parameter pairs and selects the lexicographically first
minimizer.

We additionally compare with study-specific finite-domain
adaptations of qBang, 2-QNSCD, ICD and Prog-QAOA. Each
stochastic optimizer is evaluated ten times per instance.

Regression is evaluated by mean squared error (MSE) on the
held-out responses, classification by prediction accuracy,
clustering by adjusted Rand index (ARI), and matrix reconstruction
by MSE against the noise-free matrix. Supplementary Methods~5 details the input encoding, reference solvers and scoring rules.

\paragraph{Public rating datasets.}

We construct five train--validation--test partitions per dataset for MovieLens 100K and FilmTrust. Within each partition, training observations determine the model parameters, features and neighborhoods, validation observations select hyperparameters, and the same retained test pairs are used for all predictors. We exclude validation and test pairs with users or items absent from training. Training sets can overlap across partitions. We report test RMSE and MAE and estimate uncertainty using 5,000 paired user-cluster bootstrap replicates per partition (Supplementary Methods~5).

Full-dataset model fitting is classical. The reversible circuit computes the fusion readout with 16 binary fractional bits (Q16), combining two scores with a neighborhood correction (Supplementary Equation~(75)). We test complete reversible training separately on small rating graphs (Supplementary Methods~5).

The certification criteria, adaptive selection policies
and dynamic programming procedures for the complementary
classical label-access experiments are detailed in
Supplementary Methods~7.

\section{Data availability}
The data supporting the findings of this study have been deposited in Zenodo and are publicly available at \url{https://doi.org/10.5281/zenodo.25386939}.

\section{Code availability}
The source code for the programmable dual-block quantum alternating minimization framework, including the scripts used for circuit synthesis, classical simulation and resource analysis, is publicly available on GitHub (\url{https://github.com/Lijy207/two-block-qam}). An archived version of the code is available on Zenodo
(\url{https://doi.org/10.5281/zenodo.25382410}).

\renewcommand{\bibsection}{\section{\refname}}

\section{Acknowledgements}
The authors acknowledge Central South University and Guangxi Normal University for their institutional and infrastructural support.

\section{Author contributions}
J.L. conceived and developed the programmable quantum alternating minimization framework, derived the theoretical results, and conducted the experiments. H.X. contributed to circuit implementation, experimental validation and formal analysis. J.S. and S.Z. supervised the research and contributed to methodological refinement. J.L. wrote the initial draft of the manuscript. All authors (J.L., H.X., J.S. and S.Z.) discussed the results and contributed to the writing, review and editing of the final manuscript.

\section{Funding}
This work was supported by the National Natural Science Foundation of China (Grant No.~62602570) and the Frontier Interdisciplinary Direction Quantum Technology Project of Central South University.

\section{Competing Interests}
The authors declare no competing interests.

\clearpage
\makeatletter
\let\@currentlabel\@empty
\makeatother
\setcounter{figure}{0}
\setcounter{equation}{0}
\renewcommand*{\theHfigure}{supp.\arabic{figure}}
\renewcommand*{\theHequation}{supp.\arabic{equation}}
\renewcommand{\figurename}{Supplementary Fig.}
\hypersetup{bookmarksdepth=1,linkcolor=black,citecolor=black,urlcolor=black}
\pdfbookmark[0]{Supplementary Information}{pqam.supplement}
\begin{center}
{\fontsize{15}{19}\selectfont\bfseries Programmable quantum alternating minimization\\circuits for multiple learning objectives\par}
\vspace{1.4em}
{\Large Supplementary Information\par}
\vspace{1.3em}
{\large Jiaye Li, Hang Xu, Jinjing Shi\textsuperscript{*} and Shichao Zhang\textsuperscript{*}\par}
\vspace{0.5em}
\textsuperscript{*}Corresponding authors. E-mail(s): \href{mailto:shijinjing@csu.edu.cn}{shijinjing@csu.edu.cn}; \href{mailto:zhangsc@gxnu.edu.cn}{zhangsc@gxnu.edu.cn}
\end{center}
\vspace{1.8em}
\noindent{\large\bfseries Supplementary Methods}\par
\medskip
\begingroup
\renewcommand{\arraystretch}{1.34}
\noindent\begin{tabularx}{\linewidth}{@{}r>{\raggedright\arraybackslash}Xr@{}}
	1 & \hyperref[sm:1]{Theoretical foundations and proofs} & \pageref{sm:1}\\
	2 & \hyperref[sm:2]{Reversible implementations of shared conditional updates} & \pageref{sm:2}\\
	3 & \hyperref[sm:3]{Register allocation and circuit complexity} & \pageref{sm:3}\\
	4 & \hyperref[sm:4]{Objective catalogs and numerical representations} & \pageref{sm:4}\\
	5 & \hyperref[sm:5]{Experimental protocols and baseline implementations} & \pageref{sm:5}\\
	6 & \hyperref[sm:6]{Additional learning and rating prediction results} & \pageref{sm:6}\\
	7 & \hyperref[sm:7]{Adaptive label access and dynamic programming} & \pageref{sm:7}\\
\end{tabularx}
\par\vspace{1.4em}
\noindent{\large\bfseries Supplementary figures}\par
\medskip
\noindent\begin{tabularx}{\linewidth}{@{}l>{\raggedright\arraybackslash}Xr@{}}
	Fig.~\ref{fig:loss_update_circuit} & \hyperref[fig:loss_update_circuit]{Loss-difference update circuit} & \pageref{fig:loss_update_circuit}\\
	Fig.~\ref{fig:penalty_update_circuit} & \hyperref[fig:penalty_update_circuit]{Penalty-increment update circuit} & \pageref{fig:penalty_update_circuit}\\
	Fig.~\ref{fig:adaptive_label_access} & \hyperref[fig:adaptive_label_access]{Adaptive label access for reliable prediction} & \pageref{fig:adaptive_label_access}\\
\end{tabularx}
\endgroup
\clearpage

\Needspace{8\baselineskip}
\section{\texorpdfstring{Supplementary Methods~1\\[3pt]Theoretical foundations and proofs}{Supplementary Methods 1. Theoretical foundations and proofs}}\label{sm:1}

\paragraph{Sufficient conditions for circuit reuse.}

We use the notation and proposition numbers of the main text. The conditional minimizers $h_{\mathrm{A}}$ and $h_{\mathrm{B}}$ act on the same finite domains for all compatible objectives, with a common descriptor encoding, arithmetic range, tie-breaking rule and workspace allocation. The catalog in Algorithm~1 of the main text is indexed from 1, whereas circuit addresses start at 0. In a sequential layout, catalog entry $k$ occupies address $k-1$.

Under these conditions, the shared reversible update operators can be constructed as
\begin{equation}
	\begin{aligned}
		U_{\mathrm{X}}
		\lvert\boldsymbol{\theta}_m\rangle_{\mathrm{P}}
		\lvert\mathbf{x}\rangle
		\lvert\mathbf{z}\rangle
		=
		\lvert\boldsymbol{\theta}_m\rangle_{\mathrm{P}}
		\lvert\mathbf{x}\rangle
		\lvert\mathbf{z}\oplus
		h_{\mathrm{X}}(\mathbf{x};\boldsymbol{\theta}_m)\rangle,
		\ \mathrm{X}\in\{\mathrm{A},\mathrm{B}\},
	\end{aligned}
	\label{eq:shared_reversible_operator}
\end{equation}
where $\mathbf{x}$ denotes the non-descriptor inputs to the corresponding conditional update. For any fixed descriptor and admissible input, the XOR mapping is invertible because the descriptor and input registers are preserved. A reversible implementation can therefore be obtained by computing the conditional update, copying its binary encoding into the designated parameter register and uncomputing the temporary workspace. The same gate sequence consequently evaluates objective-dependent conditional minimizers through different descriptor values, rather than through independently compiled objective branches.

Introducing an additional compatible objective requires modifying only the descriptor-loading operator, provided that the objective address capacity, descriptor format, numerical precision, arithmetic ranges and shared register layout remain unchanged. Reuse of the complete training and prediction circuit additionally requires compatible prediction rules and intermediate model-selection operations. In particular, when multiple initializations are used, the descriptors must retain sufficient objective information to support the comparisons required for terminal model selection.

These conditions establish the structural feasibility of circuit reuse, but do not guarantee a reduction in total circuit resources, which also depend on descriptor loading, reversible arithmetic and circuit compilation. Different objective families may require distinct update modules. Accordingly, the loss-difference and penalty-increment constructions described below achieve circuit reuse within their respective compatible objective families, without requiring identical gate sequences across the two families.

\paragraph{Model selection and reversible execution.}

In Algorithm~1 of the main text, $U_{\mathrm{A}}^{(j,t)}$ and $U_{\mathrm{B}}^{(j,t)}$ denote instances of the shared update operators $U_{\mathrm{A}}$ and $U_{\mathrm{B}}$ acting on the parameter registers associated with initialization $j$ and round $t$, respectively. The updates follow main-text Eqs.~(6) and (7), writing new parameters into fresh registers while retaining the information required for uncomputation. The operator $U_{\mathrm{sel}}$ reversibly selects the terminal model with the lowest objective value using the prescribed tie-breaking rule, whereas $U_{\mathrm{pred}}$ computes the prediction for query $q$. The comparator $Q_\tau$ encodes the threshold decision $g_m(q)=\mathbb{I}[\widehat{y}_m\geq\tau]$ into a zero-initialized decision bit. The operators $C$ and $Z_g$ implement numerical copying and phase marking, respectively. All loops and output-mode selections are resolved during circuit construction, while objective-dependent computations are executed coherently without intermediate measurements or classical feedback.

\Needspace{7\baselineskip}
\paragraph{Proof of Proposition 1. Loss-difference updates.}
Since $a_i b_j\in\{0,1\}$, the loss associated with each observed
rating can be expressed as
\begin{equation}
	\begin{aligned}
		\ell_m(R_{ij}-2-2a_i b_j)
		={}\ell_m(R_{ij}-2)
		-a_i b_j\Delta_m(R_{ij}).
	\end{aligned}
	\label{eq:loss_decomposition}
\end{equation}

Substituting Eq.~\eqref{eq:loss_decomposition} into
main-text Eq.~(8) yields
\begin{equation}
	\begin{aligned}
		F_m={}C_m
		-\sum_{i,j}M_{ij}a_i b_j\Delta_m(R_{ij})
		+\lambda\bigl(\sum_i a_i+\sum_j b_j\bigr),
	\end{aligned}
	\label{eq:loss_equivalent_objective}
\end{equation}
where
$C_m=\sum_{i,j}M_{ij}\ell_m(R_{ij}-2)$
is independent of both parameter blocks.

For fixed $\mathbf{B}$, the objective is separable with respect
to the binary variables $a_i$. Changing $a_i$ from 0 to 1
changes the objective by
\begin{equation}
	\lambda-\sum_j M_{ij}b_j\Delta_m(R_{ij}).
	\label{eq:binary_objective_difference}
\end{equation}

The minimizing value is therefore 1 if the difference is
strictly negative and 0 otherwise. This establishes
main-text Eq.~(11). Interchanging the roles of the
two parameter blocks establishes main-text Eq.~(12).
Because the conditional objectives are separable, the
coordinate-wise minimizers jointly constitute an exact minimizer
of the corresponding parameter block. \unskip\hfill\mbox{$\square$}

\Needspace{7\baselineskip}
\paragraph{Proof of Proposition 2. Quantization error for loss differences.}
Nearest-integer rounding gives the entrywise error bound
\begin{equation}
	\left|
	\widetilde{\Delta}_{m,f}(r)-\Delta_m(r)
	\right|
	\leq 2^{-f-1}.
	\label{eq:loss_entrywise_error}
\end{equation}

Since $M_{ij}b_j^{(t)}\in\{0,1\}$, the triangle inequality
yields
\begin{equation}
	\begin{aligned}
		&\left|
		\widetilde{S}_{m,i}^{(t)}-S_{m,i}^{(t)}
		\right|\\
		&\quad\leq
		\sum_j M_{ij}b_j^{(t)}
		\left|
		\widetilde{\Delta}_{m,f}(R_{ij})
		-\Delta_m(R_{ij})
		\right|\\
		&\quad\leq\kappa_i^{(t)}2^{-f-1}.
	\end{aligned}
\end{equation}

If main-text Eq.~(17) holds, the
quantization error is smaller than the distance between the
unquantized statistic and the decision threshold.
Therefore, $\widetilde{S}_{m,i}^{(t)}-\lambda$ and
$S_{m,i}^{(t)}-\lambda$ have the same sign, establishing the
equality of the corresponding conditional updates.
\unskip\hfill\mbox{$\square$}

The same argument applies to updates of the second parameter
block. If the sufficient margin condition holds for every
conditional comparison along the unquantized optimization
trajectory, induction over the alternating updates establishes
that the quantized and unquantized parameter trajectories
coincide throughout the prescribed $T$ rounds. Comparisons
whose margins do not satisfy
main-text Eq.~(17) are not necessarily
incorrect, but their invariance is not guaranteed by the
error bound. In particular, exact threshold ties require
separate consideration of the rounding and tie-breaking rules.

This result relates numerical precision to the local observation
structure and the margin of each conditional comparison,
rather than to the matrix dimensions alone.

\Needspace{7\baselineskip}
\paragraph{Proof of Proposition 3. Discrete convexity and conditional minimization.}
Since $H_i\geq 0$, the second finite difference satisfies
\begin{equation}
	\begin{aligned}
		d_{m,i}(k+1)-d_{m,i}(k)
		 =2H_i+\eta_m(k+1)-\eta_m(k)
		\geq 0,
	\end{aligned}
	\label{eq:penalty_discrete_convexity}
\end{equation}
for $1\leq k<L$. Hence the strictly negative adjacent differences
form a prefix of the ordered candidate magnitudes. If this
prefix has length $z_i^\star$, the identity
\begin{equation}
	\phi_{m,i}(z)-\phi_{m,i}(0)
	=\sum_{k=1}^{z}d_{m,i}(k)
	\label{eq:penalty_telescoping}
\end{equation}
shows that the objective decreases strictly up to $z_i^\star$
and is nondecreasing thereafter. This also covers the cases
$z_i^\star=0$ and $z_i^\star=L$. Counting strictly negative
differences therefore selects the smallest minimizing magnitude,
including when one or more adjacent differences vanish.
For $C_i\neq 0$, main-text Eq.~(24) minimizes the
linear term at the selected magnitude. If $C_i=0$, the
nonnegativity of $H_i$ and the penalty increments ensures
that the smallest minimizing magnitude is zero. Finally, the
objective with $\mathbf{B}$ fixed is separable in the variables
$a_i$, so their conditional minimizers jointly minimize the
block objective. Interchanging the row and column indices
establishes the corresponding result for $\mathbf{B}$.
\unskip\hfill\mbox{$\square$}

\Needspace{7\baselineskip}
\paragraph{Proof of Proposition 4. Exactness of quantized penalty increments.}
Using the fixed-point notation of Supplementary Methods~4, the rounding error in the decoded adjacent difference is bounded by
\begin{equation}
	\left|2^{-f}D_{m,i,f}(k)-d_{m,i}(k)\right|
	=\left|\bar{\eta}_{m,f}(k)-\eta_m(k)\right|
	\leq 2^{-f-1}.
	\label{eq:penalty_quantization_error_bound}
\end{equation}

Because $H_i$ and $C_i$ are integers, $d_{m,i}(k)$ belongs to
$Q^{-1}\mathbb{Z}$. Every nonzero difference thus satisfies
$|d_{m,i}(k)|\geq Q^{-1}$, and
main-text Eq.~(25) ensures that its
sign is unchanged by quantization. If $d_{m,i}(k)=0$, then
\begin{equation}
	\eta_m(k)=2|C_i|-(2k-1)H_i\in\mathbb{Z}.
\end{equation}
Such an increment is exactly representable for every nonnegative
integer $f$, so $D_{m,i,f}(k)=0$. The strict comparisons,
including ties, therefore agree for all candidate magnitudes.
By main-text Eqs.~(23) and (24),
the selected magnitudes and signed factors coincide. For
$Q=1000$, the condition is satisfied at $f=9$, since
$2^{-10}=0.0009765625<10^{-3}$. Increasing $f$ preserves the
inequality. \unskip\hfill\mbox{$\square$}

Starting from identical initial factors, induction over the
successive conditional updates gives equality of the entire
fixed-point and exact rational parameter trajectories for any
prescribed $T$. This result also guarantees agreement of the
predictions computed exactly from the resulting integer factors.
The nine-fractional-bit condition is a sufficient guarantee for
this rational penalty family, rather than a universal minimum
precision for arbitrary regularizers. It does not depend on the
matrix dimensions or number of alternating rounds, although the
integer register widths must still accommodate the problem size.

\Needspace{7\baselineskip}
\paragraph{Proof of Proposition 5. Coherent prediction and uncomputation.}
For a computational-basis objective address $m$, the
reversible forward computation satisfies
\begin{equation}
	U\lvert m\rangle\lvert 0\rangle_{\mathrm{W}}
	=
	\lvert m\rangle\lvert w_m\rangle_{\mathrm{W}},
	\label{eq:coherent_forward_state}
\end{equation}
where $\lvert w_m\rangle_{\mathrm{W}}$ contains the encoded
prediction $\widehat{y}_m$ and the intermediate information
required for uncomputation.

The copying operator $C$ acts on the prediction subregister
of $\mathrm{W}$ and the independently initialized output
register $\mathrm{Y}$, yielding
\begin{equation}
	\begin{aligned}
		C\lvert m\rangle
		\lvert w_m\rangle_{\mathrm{W}}
		\lvert 0\rangle_{\mathrm{Y}}
		=
		\lvert m\rangle
		\lvert w_m\rangle_{\mathrm{W}}
		\lvert\widehat{y}_m\rangle_{\mathrm{Y}}.
	\end{aligned}
	\label{eq:coherent_copy_state}
\end{equation}

Because $U^\dagger$ acts trivially on $\mathrm{Y}$, applying
the inverse computation gives
\begin{equation}
	\begin{aligned}
		U^\dagger C U
		\lvert m\rangle
		\lvert 0\rangle_{\mathrm{W}}
		\lvert 0\rangle_{\mathrm{Y}}
		=
		\lvert m\rangle
		\lvert 0\rangle_{\mathrm{W}}
		\lvert\widehat{y}_m\rangle_{\mathrm{Y}}.
	\end{aligned}
	\label{eq:numerical_interface_correctness}
\end{equation}

Extending this equality by linearity to
$\sum_m\alpha_m\lvert m\rangle$ establishes
main-text Eq.~(26).

For the phase interface, the forward computation satisfies
\begin{equation}
	U_g\lvert m\rangle\lvert 0\rangle_{\mathrm{W}}
	=
	\lvert m\rangle
	\lvert w'_m\rangle_{\mathrm{W}'}
	\lvert g_m(q)\rangle_{\mathrm{g}},
	\label{eq:phase_forward_state}
\end{equation}
where $\mathrm{W}'$ denotes the workspace excluding the
decision qubit $\mathrm{g}$. Since
\begin{equation}
	Z_g\lvert g_m(q)\rangle_{\mathrm{g}}
	=
	(-1)^{g_m(q)}
	\lvert g_m(q)\rangle_{\mathrm{g}},
\end{equation}
the application of $Z_g$ changes only the phase of the
corresponding computational-basis branch. Consequently,
\begin{equation}
	\begin{aligned}
		U_g^\dagger Z_g U_g
		\lvert m\rangle\lvert 0\rangle_{\mathrm{W}}
		=
		(-1)^{g_m(q)}
		\lvert m\rangle\lvert 0\rangle_{\mathrm{W}}.
	\end{aligned}
	\label{eq:phase_interface_correctness}
\end{equation}

Linearity then establishes main-text Eq.~(28)
for arbitrary normalized objective superpositions.
In both interfaces, the workspace is disentangled from
the retained output and restored to its initial state.
\unskip\hfill\mbox{$\square$}

The proposition establishes the exactness of both interfaces
with respect to the encoded deterministic prediction under
the ideal logical gate model. It does not imply global
optimality of the learned parameters or equivalence between
finite-precision and unquantized predictions, which depend
on the underlying conditional updates and numerical
representations.

Together, these two interfaces enable coherent access to
numerically encoded predictions or prediction-dependent
phases without intermediate measurements or classical
feedback. The numerical interface preserves the coherent
association between objective addresses and their predictions,
whereas the phase interface marks objective-dependent decisions
without retaining numerical prediction registers. Both
interfaces allow predictions associated with different
learning objectives to participate in subsequent quantum
computation, rather than providing simultaneous classical
access to all predictions through a single measurement.

\FloatBarrier
\Needspace{8\baselineskip}
\section{\texorpdfstring{Supplementary Methods~2\\[3pt]Reversible implementations of shared\\conditional updates}{Supplementary Methods 2. Reversible implementations of shared conditional updates}}\label{sm:2}

\paragraph{Loss-difference updates.}

\begin{figure*}[!htbp]
	\centering

	\textbf{a}\par
	\medskip

\begin{quantikz}[
	row sep=0.25cm,
	ampersand replacement=\&,
	column sep=0.35cm
	]
	\lstick{$\lvert M_{ij}\rangle$}
	\& \ctrl{2}
	\& \qw
	\& \qw
	\& \qw
	\& \ctrl{2}
	\& \qw
	\\[0.24cm]
	\lstick{$\lvert b_j^{(t)}\rangle$}
	\& \ctrl{1}
	\& \qw
	\& \qw
	\& \qw
	\& \ctrl{1}
	\& \qw
	\\[0.14cm]
	\lstick{$\lvert0\rangle_{\mathrm{e}}$}
	\& \targ{}
	\& \qw
	\& \ctrl{3}
	\& \qw
	\& \targ{}
	\& \rstick{$\lvert0\rangle_{\mathrm{e}}$}\qw
	\\
	\lstick{$\lvert\boldsymbol{\theta}_m\rangle_{\mathrm{P}}$}
	\& \qw
	\& \gate[wires=3]{U_{\mathrm{look}}}
	\& \qw
	\& \gate[wires=3]{U_{\mathrm{look}}^\dagger}
	\& \qw
	\& \qw
	\\
	\lstick{$\lvert R_{ij}\rangle$}
	\& \qw
	\&
	\& \qw
	\&
	\& \qw
	\& \qw
	\\
	\lstick{$\lvert0\rangle_{\mathrm{V}}$}
	\& \qw
	\&
	\& \gate[wires=2]{\mathrm{ADD}}
	\&
	\& \qw
	\& \rstick{$\lvert0\rangle_{\mathrm{V}}$}\qw
	\\
	\lstick{$\lvert s\rangle_{\mathrm{S}}$}
	\& \qw
	\& \qw
	\&
	\& \qw
	\& \qw
	\& \rstick{$\lvert s'\rangle_{\mathrm{S}}$}\qw
\end{quantikz}

	\bigskip

	\textbf{b}\par
	\medskip

	\begin{quantikz}[row sep=0.3cm,ampersand replacement=\&,column sep=0.5cm]
		\lstick{$\lvert\mathbf{x}_i\rangle$}
		\& \gate[wires=3]{U_{\mathrm{acc},i}}
		\& \qw
		\& \gate[wires=3]{U_{\mathrm{acc},i}^{\dagger}}
		\& \rstick{$\lvert\mathbf{x}_i\rangle$}\qw
		\\
		\lstick{$\lvert0\rangle_{\mathrm{E}}$}
		\&
		\& \qw
		\&
		\& \rstick{$\lvert0\rangle_{\mathrm{E}}$}\qw
		\\
		\lstick{$\lvert0\rangle_{\mathrm{S}}$}
		\&
		\& \gate[wires=2]{Q_{\lambda,f}}
		\&
		\& \rstick{$\lvert0\rangle_{\mathrm{S}}$}\qw
		\\
		\lstick{$\lvert0\rangle$}
		\& \qw
		\&
		\& \qw
		\& \rstick{$\lvert\widetilde{a}_i^{(t+1)}\rangle$}\qw
	\end{quantikz}

	\caption{\textbf{Reversible circuit implementation of
			loss-difference-based conditional updates.}
		\textbf{a,} Mask-controlled accumulation of an individual
		loss-difference term. A Toffoli gate computes the activation
		bit $e_{ij}=M_{ij}b_j^{(t)}$, and the reversible lookup
		operator $U_{\mathrm{look}}$ loads the signed descriptor
		value $v=d_{m,f}(R_{ij})$ into the temporary register
		$\mathrm{V}$. The controlled adder $\mathrm{ADD}$ updates
		the accumulator $\mathrm{S}$ to $s'=(s+e_{ij}v)\bmod 2^{w_i}$.
		Inverse lookup and activation operations restore the
		temporary registers to zero.
		\textbf{b,} Reversible coordinate update through
		accumulation, comparison and uncomputation.
		The operator $U_{\mathrm{acc},i}$ computes the complete
		masked integer statistic, and $Q_{\lambda,f}$ writes the
		threshold comparison result into a separate parameter
		register. The inverse accumulation operator restores
		the accumulator and temporary workspace while preserving
		the updated binary parameter. Multiqubit registers and
		arithmetic modules are represented by single wires and
		grouped operators for clarity.}
	\label{fig:loss_update_circuit}
\end{figure*}
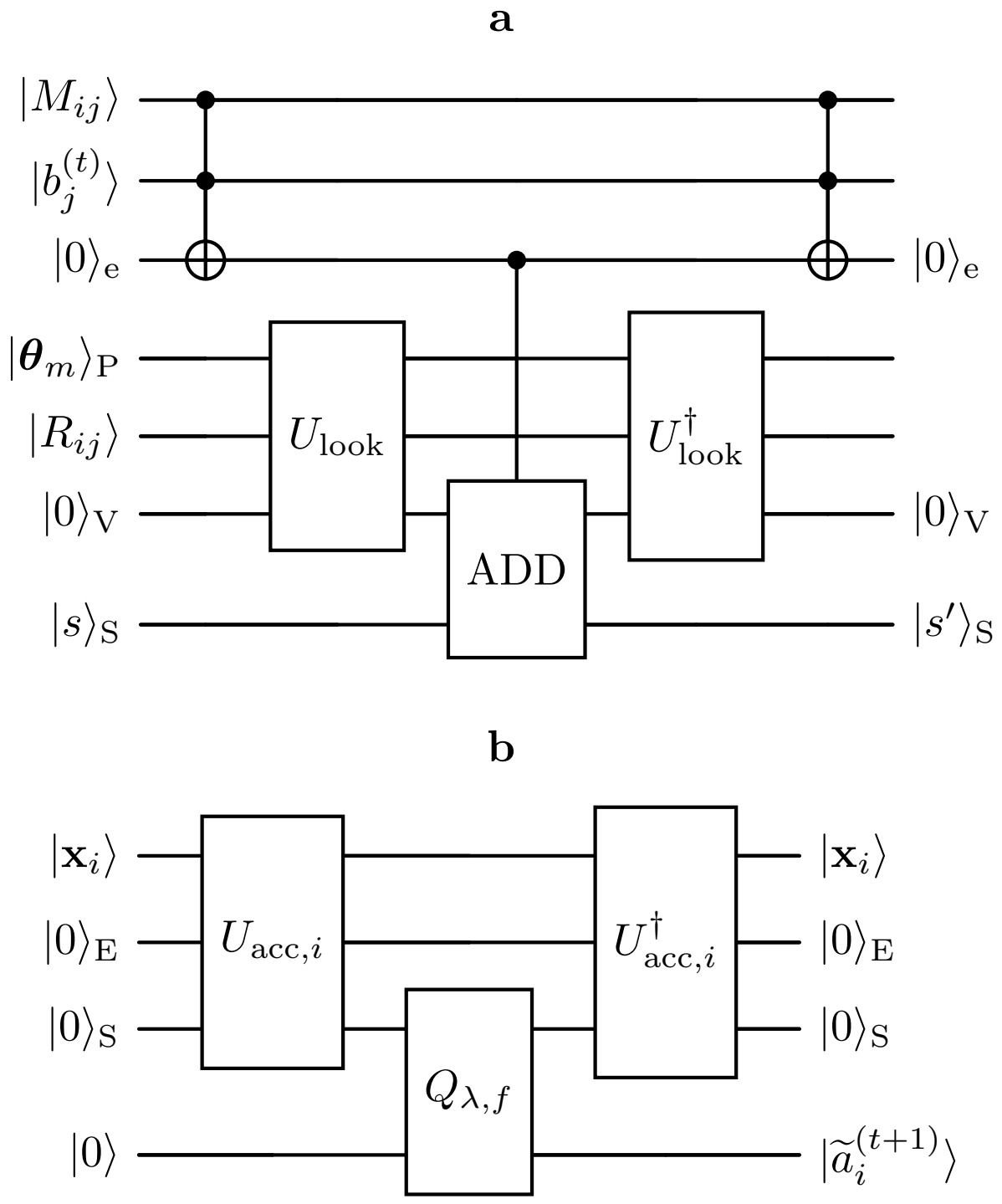

Supplementary Fig.~\ref{fig:loss_update_circuit} shows the accumulation and comparison circuits. Supplementary Methods~4 defines the integer descriptors for both update families.

Equations~(11) and (12) of the main text
separate objective-specific loss differences from the common
operations of mask-controlled accumulation and threshold
comparison (main-text Fig.~5b). Consequently,
different loss functions within this family can be accommodated
by changing their numerical descriptors while retaining the
shared conditional update circuit. The construction satisfies
the circuit-reuse conditions in
main-text Eqs.~(6)
and (7), provided that the
descriptor encoding, arithmetic ranges and register layout
remain compatible. All item factors are initialized to 1.

The arithmetic implementation comprises descriptor lookup,
mask-controlled accumulation, signed threshold comparison
and uncomputation. Let $\mathcal{N}_i$ denote the set of
candidate positions processed for coordinate $a_i$, with
$d_i=|\mathcal{N}_i|$. The descriptor register $\mathrm{P}$
contains the five signed integers
$\{d_{m,f}(r)\}_{r=1}^{5}$, each encoded using $p$ bits.
Let $D_f$ be a prescribed upper bound on their absolute values,
such that
\begin{equation}
	|d_{m,f}(r)|\leq D_f
\end{equation}
for all supported objectives and rating values.

A signed accumulator register $\mathrm{S}$ of width $w_i$
is allocated to represent the masked sum. To avoid overflow
during accumulation and comparison, its width is chosen to
satisfy
\begin{equation}
	w_i\geq p,\
	2^{w_i-1}>
	\max\left\{d_iD_f,\,2^f\lambda\right\}.
	\label{eq:loss_accumulator_width}
\end{equation}

The arithmetic uses two's-complement integer encodings.
All input registers are preserved during the conditional
update.

For each candidate position $j\in\mathcal{N}_i$, a Toffoli
gate computes the mask-controlled activation bit
\begin{equation}
	e_{ij}=M_{ij}b_j^{(t)}
	\label{eq:loss_activation_bit}
\end{equation}
into a zero-initialized ancillary qubit. A reversible lookup
operator subsequently loads the corresponding signed loss
difference into a temporary register $\mathrm{V}$:
\begin{equation}
	\begin{aligned}
		U_{\mathrm{look}}
		\lvert\boldsymbol{\theta}_m\rangle_{\mathrm{P}}
		\lvert R_{ij}\rangle
		\lvert 0\rangle_{\mathrm{V}}
		=
		\lvert\boldsymbol{\theta}_m\rangle_{\mathrm{P}}
		\lvert R_{ij}\rangle
		\lvert d_{m,f}(R_{ij})\rangle_{\mathrm{V}},
	\end{aligned}
	\label{eq:loss_reversible_lookup}
\end{equation}
where the descriptor in $\mathrm{P}$ is represented by its
fixed-point binary encoding. The loaded value is sign-extended
to the accumulator width.

The lookup operator can be realized using controlled-$X$
operations conditioned jointly on the rating address and
the corresponding descriptor bits. Because the descriptor
bits are treated as quantum inputs rather than hard-coded
gate parameters, the lookup structure is independent of the
selected objective.

A controlled reversible adder then performs the transformation
\begin{equation}
	\begin{aligned}
		\lvert e_{ij}\rangle
		\lvert v\rangle_{\mathrm{V}}
		\lvert s\rangle_{\mathrm{S}}
		\longmapsto
		\lvert e_{ij}\rangle
		\lvert v\rangle_{\mathrm{V}}
		\lvert (s+e_{ij}v)\bmod 2^{w_i}\rangle_{\mathrm{S}},
	\end{aligned}
	\label{eq:loss_controlled_addition}
\end{equation}
where $v=d_{m,f}(R_{ij})$. For an accumulator initialized
to zero, Eq.~\eqref{eq:loss_accumulator_width} ensures that
the signed value after each complete addition equals the
intended partial sum. The individual gate operations within
an addition use modular arithmetic.

For a constructive gate-level realization, controlled addition
can be decomposed into conditional binary increments. Let
$v_\ell$ and $s_\ell$ denote the bits of $\mathrm{V}$ and
$\mathrm{S}$, respectively, indexed from the least significant
bit. For each $\ell=0,\ldots,w_i-1$, the addition of
$e_{ij}v_\ell 2^\ell$ is implemented by the following ordered
multi-controlled-$X$ operations:
\begin{equation}
	\begin{aligned}
		s_k&\longleftarrow
		s_k\oplus
		\left(
		e_{ij}v_\ell
		\prod_{u=\ell}^{k-1}s_u
		\right),\\
		&\hspace{35pt}
		k=w_i-1,\ldots,\ell+1,\\
		s_\ell&\longleftarrow
		s_\ell\oplus(e_{ij}v_\ell).
	\end{aligned}
	\label{eq:loss_adder_gate_decomposition}
\end{equation}

The descending order of the target bits preserves the
lower-order control bits until the corresponding carry
operations have been applied. Multi-controlled-$X$ gates
can subsequently be decomposed into $X$, CX and CCX gates
using clean ancillary qubits. This construction provides
an explicit reference realization of the arithmetic mapping;
the particular gate ordering and decomposition may differ
from those used in the optimized circuits for resource
measurements.

After controlled addition, the lookup operator and activation
gate are reversed, restoring $\mathrm{V}$ and the activation
qubit to zero. Denoting this complete accumulation module by
$U_{\mathrm{term},ij}$, its effective action is
\begin{equation}
	\begin{aligned}
		U_{\mathrm{term},ij}
		\lvert\mathbf{x}_{ij}\rangle
		\lvert s\rangle_{\mathrm{S}}
		\lvert 0\rangle_{\mathrm{E}}
		&=\lvert\mathbf{x}_{ij}\rangle
		\lvert s'\rangle_{\mathrm{S}}
		\lvert 0\rangle_{\mathrm{E}},\\
		s'&=\bigl(s+M_{ij}b_j^{(t)}d_{m,f}(R_{ij})\bigr)
		\bmod 2^{w_i},
	\end{aligned}
	\label{eq:loss_single_term_circuit}
\end{equation}
where $\mathbf{x}_{ij}$ encodes the preserved inputs and
$\mathrm{E}$ comprises the temporary lookup and arithmetic
registers.

For a fixed ordering
$\mathcal{N}_i=\{j_1,\ldots,j_{d_i}\}$,
the complete accumulation operator is
\begin{equation}
	U_{\mathrm{acc},i}
	=
	U_{\mathrm{term},ij_{d_i}}
	\cdots
	U_{\mathrm{term},ij_1}.
	\label{eq:loss_accumulation_operator}
\end{equation}
Starting from a zero-initialized accumulator, this operator
computes the integer statistic
\begin{equation}
	S_{m,i,f}^{(t)}
	=
	\sum_{j\in\mathcal{N}_i}
	M_{ij}b_j^{(t)}d_{m,f}(R_{ij}).
	\label{eq:loss_integer_accumulation}
\end{equation}

A reversible signed comparator $Q_{\lambda,f}$ evaluates
the strict threshold condition and writes the resulting bit
into the designated parameter register:
\begin{equation}
	\begin{aligned}
		Q_{\lambda,f}
		\lvert s\rangle_{\mathrm{S}}\lvert z\rangle
		=
		\lvert s\rangle_{\mathrm{S}}
		\lvert z\oplus
		\mathbb{I}[s>2^f\lambda]\rangle.
	\end{aligned}
	\label{eq:loss_reversible_comparator}
\end{equation}

For a gate-level realization of signed comparison, the sign
bits of the accumulator encoding and the constant threshold
encoding can be inverted logically to obtain an equivalent
unsigned comparison. Let $\bar{s}_k$ and $\bar{c}_k$ denote
the resulting binary representations, where $c=2^f\lambda$.
The strict comparison can then be expressed as
\begin{equation}
	\mathbb{I}[s>c]
	=
	\bigoplus_{k=0}^{w_i-1}
	\left(
	\bar{s}_k(1-\bar{c}_k)
	\prod_{u=k+1}^{w_i-1}
	\mathbb{I}[\bar{s}_u=\bar{c}_u]
	\right).
	\label{eq:loss_comparator_decomposition}
\end{equation}

The terms are mutually exclusive because each term identifies
the most significant differing bit. Since the threshold is
fixed, the comparator can be implemented through
multi-controlled-$X$ gates acting on the output bit, with
negative controls realized by conjugation with $X$ gates.

Combining accumulation, comparison and inverse accumulation
gives the reversible coordinate-update operator
\begin{equation}
	U_{a_i}
	=
	U_{\mathrm{acc},i}^{\dagger}
	Q_{\lambda,f}
	U_{\mathrm{acc},i}.
	\label{eq:loss_coordinate_update_circuit}
\end{equation}

Its effective action is
\begin{equation}
	\begin{aligned}
		U_{a_i}
		\lvert\mathbf{x}_i\rangle
		\lvert 0\rangle_{\mathrm{S}}
		\lvert 0\rangle_{\mathrm{E}}
		\lvert 0\rangle
		=
		\lvert\mathbf{x}_i\rangle
		\lvert 0\rangle_{\mathrm{S}}
		\lvert 0\rangle_{\mathrm{E}}
		\lvert\widetilde{a}_i^{(t+1)}\rangle,
	\end{aligned}
	\label{eq:loss_clean_coordinate_update}
\end{equation}
where $\mathbf{x}_i$ encodes the preserved descriptor, rating,
mask and parameter inputs. Thus, the updated parameter is
retained while all temporary arithmetic registers are restored
to their initial states.

The complete conditional update operators $U_{\mathrm{A}}$ and $U_{\mathrm{B}}$
are constructed by applying the corresponding coordinate-update
modules:
\begin{equation}
	U_{\mathrm{A}}=\prod_{i=1}^{n}U_{a_i},
	\
	U_{\mathrm{B}}=\prod_{j=1}^{d}U_{b_j},
	\label{eq:loss_block_update_circuits}
\end{equation}
where $U_{b_j}$ is obtained by interchanging the row and column
indices. Within each parameter block, the coordinate updates
read the same fixed opposite block and write to distinct output
registers. The updated parameter blocks are stored in fresh
registers for subsequent alternating updates and global
uncomputation.

\paragraph{Local Boolean synthesis.}

For rating graphs with small local degrees, conditional updates
can alternatively be implemented through local Boolean synthesis.
Let $x_j=M_{ij}b_j$, and let $\mathbf{r}$ denote the corresponding
rating vector. The conditional update is expressed as the Boolean
function
\begin{equation}
	g_m(\mathbf{x};\mathbf{r})
	=\mathbb{I}\left[
	\sum_j x_jd_{m,f}(r_j)>2^f\lambda
	\right].
	\label{eq:loss_boolean_update}
\end{equation}
Its algebraic normal form is given by
\begin{align}
	g_m(\mathbf{x};\mathbf{r})
	&=
	\bigoplus_{\mathrm{S}\subseteq[d_i]}
	c_{m,\mathrm{S}}(\mathbf{r})
	\prod_{j\in \mathrm{S}}x_j,
	\label{eq:local_boolean_expansion}\\
	c_{m,\mathrm{S}}(\mathbf{r})
	&=
	\bigoplus_{\mathrm{V}\subseteq \mathrm{S}}
	g_m(\mathbf{1}_{\mathrm{V}};\mathbf{r}),
	\label{eq:local_boolean_coefficients}
\end{align}
where $[d_i]=\{1,\ldots,d_i\}$ indexes the local candidate
positions, $\mathbf{1}_{\mathrm{V}}$ denotes the binary indicator vector
of subset $\mathrm{V}$, and $\oplus$ denotes XOR.

Each Boolean monomial is implemented through a
multi-controlled-$X$ operation on the output parameter.
For objective-dependent coefficients, circuit reuse requires
the coefficient values to be provided through a common
reversible computation or a compatible descriptor encoding,
rather than embedding different coefficients into independently
compiled gate sequences. Common Boolean subexpressions can
then be identified and shared during circuit synthesis to
reduce redundant operations.

The Boolean representation contains at most $2^{d_i}$ subset
terms. Although it enables compact implementations for small
neighborhoods, its worst-case representation size grows
exponentially with the local degree. For larger neighborhoods,
the reversible arithmetic construction in
Eqs.~\eqref{eq:loss_accumulation_operator}--%
\eqref{eq:loss_coordinate_update_circuit}
provides an alternative implementation of the same conditional
update rule without explicit enumeration of Boolean subsets.

Together, the arithmetic and Boolean constructions implement
the exact conditional minimizers of the encoded loss objective
without intermediate measurements or classical optimizer
feedback. The loss-difference representation establishes
the information required for cross-objective circuit reuse,
whereas the finite-precision error bound characterizes when
the resulting reversible updates preserve the optimization
trajectory of the unquantized objective.

\Needspace{9\baselineskip}
\paragraph{Penalty-increment updates.}

\begin{figure*}[!htbp]
	\centering
	\textbf{a}\par\medskip
\begin{quantikz}[
	row sep=0.23cm,
	column sep=0.30cm,
	ampersand replacement=\&
	]
	\lstick{$\lvert\mathbf{x}'_i\rangle$}
	\& \gate[wires=3]{U_{\mathrm{stat},i}}
	\& \qw \& \qw \& \qw
	\& \gate[wires=3]{U_{\mathrm{stat},i}^{\dagger}}
	\& \rstick{$\lvert\mathbf{x}'_i\rangle$}\qw
	\\
	\lstick{$\lvert0\rangle_{\mathrm{E}_i}$}
	\& \& \qw \& \qw \& \qw \&
	\& \rstick{$\lvert0\rangle_{\mathrm{E}_i}$}\qw
	\\
	\lstick{$\lvert0\rangle_{\mathrm{H},\mathrm{C},\mathrm{s}}$}
	\& \& \gate[wires=4]{U_{\mathrm{cmp},i}}
	\& \gate[wires=5]{W_i}
	\& \gate[wires=4]{U_{\mathrm{cmp},i}^{\dagger}}
	\& \& \rstick{$\lvert0\rangle_{\mathrm{H},\mathrm{C},\mathrm{s}}$}\qw
	\\
	\lstick{$\lvert\boldsymbol{\theta}_m\rangle_{\mathrm{P}}$}
	\& \qw \& \& \& \& \qw
	\& \rstick{$\lvert\boldsymbol{\theta}_m\rangle_{\mathrm{P}}$}\qw
	\\[0.40cm]
	\lstick{$\lvert0\rangle_{\mathrm{F}}$}
	\& \qw \& \& \& \& \qw
	\& \rstick{$\lvert0\rangle_{\mathrm{F}}$}\qw
	\\
	\lstick{$\lvert0\rangle_{\mathrm{T}}$}
	\& \qw \& \& \& \& \qw
	\& \rstick{$\lvert0\rangle_{\mathrm{T}}$}\qw
	\\
	\lstick{$\lvert0\rangle_{\mathrm{O}}$}
	\& \qw \& \qw \& \& \qw \& \qw
	\& \rstick{$\lvert\widetilde{a}_i^{(t+1)}\rangle_{\mathrm{O}}$}\qw
\end{quantikz}

\bigskip
\textbf{b}\par\medskip

\begin{quantikz}[
	row sep=0.18cm,
	column sep=0.28cm,
	ampersand replacement=\&
	]
	\lstick{$\lvert\beta_{i,1}\rangle$}
	\& \ctrl{5} \& \qw \& \qw \& \qw \& \qw
	\& \qw \& \qw \& \ctrl{8} \& \qw
	\\[0.21cm]
	\lstick{$\lvert\beta_{i,2}\rangle$}
	\& \qw \& \ctrl{4} \& \qw \& \qw \& \ctrl{5}
	\& \qw \& \qw \& \qw \& \qw
	\\[0.21cm]
	\lstick{$\lvert\beta_{i,3}\rangle$}
	\& \qw \& \qw \& \ctrl{3} \& \qw \& \qw
	\& \qw \& \qw \& \qw \& \qw
	\\[0.21cm]
	\lstick{$\lvert\beta_{i,4}\rangle$}
	\& \qw \& \qw \& \qw \& \ctrl{2} \& \qw
	\& \ctrl{3} \& \ctrl{4} \& \qw \& \qw
	\\[0.28cm]
	\lstick{$\lvert\sigma_i^{\mathrm{C}}\rangle$}
	\& \qw \& \qw \& \qw \& \qw \& \qw
	\& \qw \& \qw \& \ctrl{4} \& \qw
	\\[0.12cm]
	\lstick{$\lvert0\rangle$}
	\& \targ{} \& \targ{} \& \targ{} \& \targ{}
	\& \qw \& \qw \& \qw \& \qw
	\& \rstick{$\lvert z_{i,0}\rangle$}\qw
	\\
	\lstick{$\lvert0\rangle$}
	\& \qw \& \qw \& \qw \& \qw
	\& \targ{} \& \targ{} \& \qw \& \qw
	\& \rstick{$\lvert z_{i,1}\rangle$}\qw
	\\
	\lstick{$\lvert0\rangle$}
	\& \qw \& \qw \& \qw \& \qw
	\& \qw \& \qw \& \targ{} \& \qw
	\& \rstick{$\lvert z_{i,2}\rangle$}\qw
	\\
	\lstick{$\lvert0\rangle$}
	\& \qw \& \qw \& \qw \& \qw
	\& \qw \& \qw \& \qw \& \targ{}
	\& \rstick{$\lvert s_i^{\mathrm{out}}\rangle$}\qw
\end{quantikz}
	\caption{\textbf{Reversible circuit implementation of
			penalty-increment-based conditional updates.}
		\textbf{a,} Register-level structure of a coordinate update.
		The statistic circuit computes $H_i$, $|C_i|$ and the sign
		bit $\sigma_i^{\mathrm{C}}$ from the preserved non-descriptor inputs
		$\mathbf{x}'_i$. The comparison circuit evaluates the adjacent differences using the loaded
		penalty increments, writing comparison flags into
		$\mathrm{F}$ and retaining intermediate arithmetic
		information in $\mathrm{T}$. The operator $W_i$ writes
		the signed factor into $\mathrm{O}$ using only the sign bit
		and the flags; other registers in the grouped operator are
		unchanged. The comparison and statistic circuits are then
		reversed. The register
		$\mathrm{E}_i$ contains intermediate statistic computations.
		\textbf{b,} Explicit magnitude and sign writing network
		for $L=4$. The comparison flags and correlation sign are
		preserved, while seven CX gates and one CCX gate write the
		three magnitude bits and the sign bit. The flags are ordered
		by candidate magnitude. Multiqubit registers in
		\textbf{a} are grouped for clarity.}
	\label{fig:penalty_update_circuit}
\end{figure*}
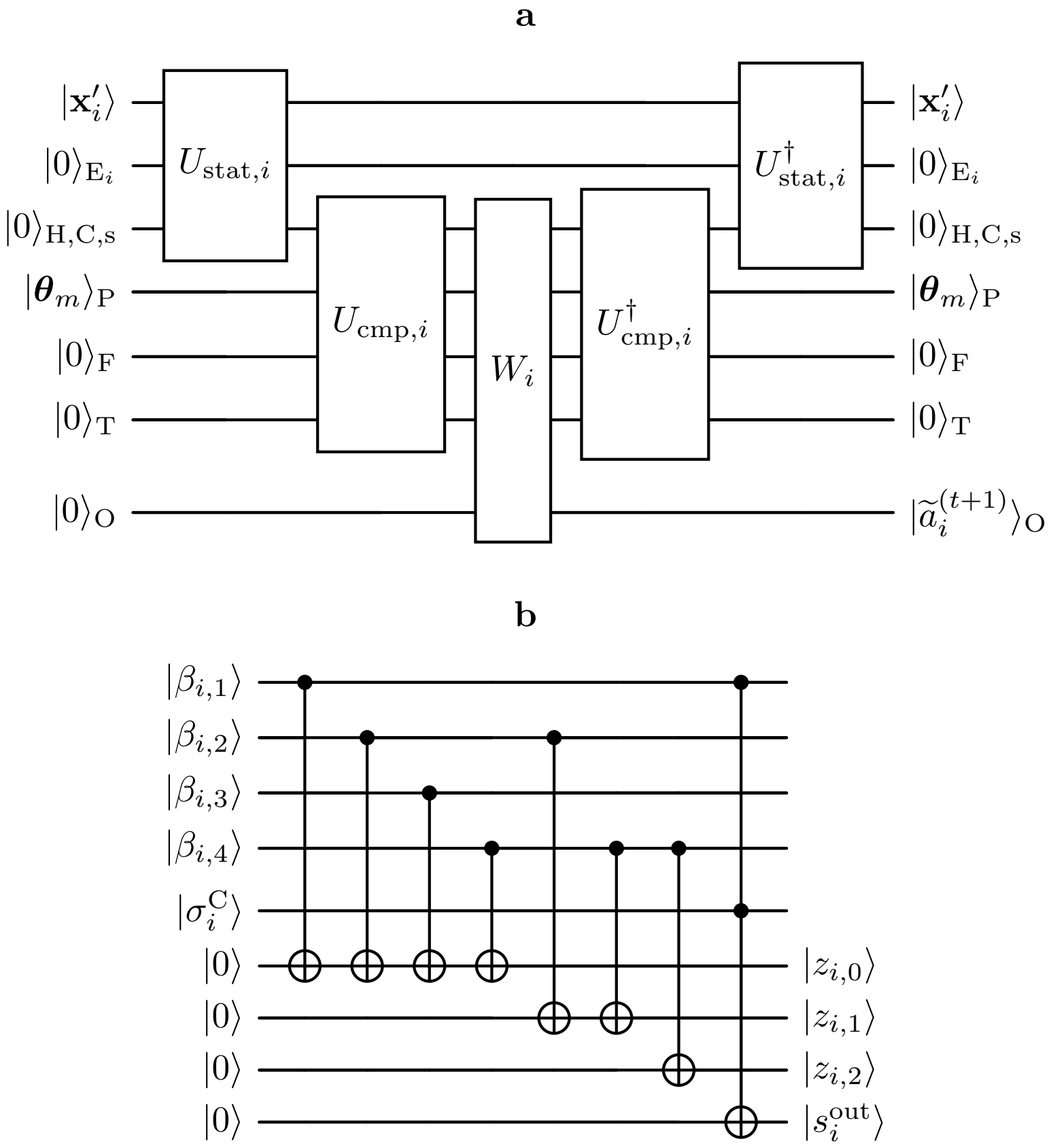

Supplementary Fig.~\ref{fig:penalty_update_circuit} shows the coordinate update and the magnitude and sign writing network.

The update sets $a_i^{(t+1)}=a_i^\star$ using statistics
computed from $\mathbf{B}^{(t)}$; the second block is updated
analogously using $\mathbf{A}^{(t+1)}$. All item factors are
initialized to 1. The representation separates penalty-specific
increments from statistic evaluation, magnitude comparisons
and sign restoration (main-text Fig.~5c).
It thus satisfies the shared-update conditions in
main-text Eqs.~(6)
and (7) when the descriptor
format, arithmetic ranges and register layout remain fixed.

The shared update circuit consists of reversible statistic
computation, parallel logical comparisons (which may be scheduled
sequentially), magnitude encoding, sign writing and uncomputation.
We use unsigned binary encodings for the penalty increments and
$H_i$, two's-complement arithmetic for the signed correlation
$C_i$, and sign--magnitude encodings for the model factors.
Let $\mathcal{N}_i$ denote the candidate positions of coordinate
$a_i$, and let $d_{\max}$ be a common upper bound on the
number of processed positions in either block. For valid observed
ratings, $|X_{ij}|\leq 2$, and therefore
\begin{equation}
	0\leq H_i\leq d_{\max}L^2,\
	|C_i|\leq 2d_{\max}L.
	\label{eq:penalty_statistic_bounds}
\end{equation}
Masked positions contribute zero. A conservative correlation
bound of $4d_{\max}L$ can also be used, as in the circuit
allocation. Let $p$ be the descriptor width per increment and
$w_{\mathrm{H}},w_{\mathrm{C}}$ the widths of $H_i$ and $|C_i|$, respectively.
It suffices to choose
\begin{equation}
	2^{w_{\mathrm{H}}}>d_{\max}L^2,\
	2^{w_{\mathrm{C}}}>4d_{\max}L,
	\label{eq:penalty_statistic_widths}
\end{equation}
with $w_{\mathrm{C}}+1$ bits for the signed correlation accumulator.
For the implemented catalog, $p=4+f$ accommodates the quantized
increments. All arithmetic widths are fixed across the compatible
objective family.

\emph{Statistic computation.}
Write the fixed factor as $b_j=(-1)^{\sigma_j^{\mathrm{B}}}u_j$ with
$u_j=|b_j|$, and write $X_{ij}=(-1)^{\chi_{ij}}v_{ij}$
with $v_{ij}=|X_{ij}|$. A masked magnitude
$u_{ij}=M_{ij}u_j$ is computed using one Toffoli operation per
magnitude bit, with a clean target when the mask and factor
are variable inputs. The statistics can then be evaluated as
\begin{equation}
	\begin{aligned}
		H_i&=\sum_{j\in\mathcal{N}_i}u_{ij}^2,\\
		C_i&=\sum_{j\in\mathcal{N}_i}
		(-1)^{\sigma_j^{\mathrm{B}}\oplus\chi_{ij}}u_{ij}v_{ij}.
	\end{aligned}
	\label{eq:penalty_masked_statistics}
\end{equation}

The products are formed by binary shift-and-add multiplication,
and signed products are obtained by conditional two's-complement
negation. Specifically, for an unsigned magnitude word $P$ and
sign bit $b$, the signed word is formed by XORing every bit of
$P$ with $b$ and then adding $b$, at a sufficient signed width.
The same operation applied to $C_i$ with its sign bit yields
$|C_i|$. The statistic circuit $U_{\mathrm{stat},i}$ retains
$H_i$, $|C_i|$ and $\sigma_i^{\mathrm{C}}=\mathbb{I}[C_i<0]$ together
with intermediate arithmetic information stored in
$\mathrm{E}_i$.

\emph{Adjacent comparisons.}
To avoid signed subtraction in the magnitude-selection circuit,
we compare the nonnegative integers
\begin{equation}
	\begin{aligned}
		P_{m,i,f}(k)&=2^f(2k-1)H_i+\widetilde{\eta}_{m,f}(k),\\
		B_{i,f}&=2^{f+1}|C_i|.
	\end{aligned}
	\label{eq:penalty_comparison_operands}
\end{equation}

The multiplication by the fixed integer $2k-1$ uses shifts and
additions, whereas scaling by powers of two requires only bit
alignment. With $p$-bit unsigned increments, a common comparison
width $w$ can be chosen to satisfy
\begin{equation}
	\begin{aligned}
		2^w>\max\bigl\{&2^f(2L-1)d_{\max}L^2+2^p-1,
		2^{f+1}(4d_{\max}L)\bigr\}.
	\end{aligned}
	\label{eq:penalty_comparison_width}
\end{equation}

For each $k$, the circuit computes the comparison flag
\begin{equation}
	\beta_{i,k}=\mathbb{I}[P_{m,i,f}(k)<B_{i,f}]
	=\mathbb{I}[D_{m,i,f}(k)<0].
	\label{eq:penalty_comparison_flag}
\end{equation}

Denote the common flag-computation circuit by $U_{\mathrm{cmp},i}$.
The descriptor words are input registers to this circuit, rather
than objective-specific gate constants.

The reversible arithmetic can be synthesized from Boolean
addition and unsigned comparison. For operand bits $x_\ell$
and $y_\ell$, indexed from the least significant bit, addition
uses the carry recursion
\begin{equation}
	\begin{aligned}
		t_\ell&=x_\ell\oplus y_\ell,\\
		s_\ell&=t_\ell\oplus c_\ell,\\
		c_{\ell+1}&=x_\ell y_\ell\oplus t_\ell c_\ell,
		\ c_0=0.
	\end{aligned}
	\label{eq:penalty_adder_recursion}
\end{equation}

Unsigned comparison of the words $x$ and $y$ uses the borrow
recursion
\begin{equation}
	\begin{aligned}
		r_{\ell+1}={}(1-x_\ell)y_\ell
		\oplus\bigl[1-(x_\ell\oplus y_\ell)\bigr]r_\ell,
		\ r_0=0,
	\end{aligned}
	\label{eq:penalty_borrow_recursion}
\end{equation}
The final borrow $r_w$ equals
$\mathbb{I}[x<y]$. In Eqs.~\eqref{eq:penalty_adder_recursion}
and \eqref{eq:penalty_borrow_recursion}, each XOR can be
written using CX gates, each conjunction using a CCX gate,
and each negation using an $X$ gate, with temporary results
stored on fresh wires when required. Shared Boolean
subexpressions and constant operands can reduce the resulting
gate sequence without changing the arithmetic mapping.

\emph{Magnitude and sign writing.}
By discrete convexity, the comparison flags satisfy
$\beta_{i,1}\geq\cdots\geq\beta_{i,\mathrm{L}}$. The magnitude
$\widetilde{z}_i^\star=\sum_k\beta_{i,k}$ can thus be encoded
without a general-purpose reversible counter. Let
$\operatorname{bit}_{\ell}(k)$ denote bit $\ell$ of the
integer $k$, and let $w_z=\lceil\log_2(L+1)\rceil$. For
$0\leq\ell<w_z$, the output magnitude bit is
\begin{equation}
	\begin{aligned}
		z_{i,\ell}={}\bigoplus_{k=1}^{L}\beta_{i,k}
		\bigl[\operatorname{bit}_{\ell}(k)
		\oplus\operatorname{bit}_{\ell}(k-1)\bigr].
	\end{aligned}
	\label{eq:penalty_prefix_encoding}
\end{equation}

Indeed, the accepted flags form a prefix of length
$\widetilde{z}_i^\star$, so the XOR of the corresponding
successive binary differences telescopes to the binary
representation of $\widetilde{z}_i^\star$. The sign bit is
\begin{equation}
	s_i^{\mathrm{out}}=\sigma_i^{\mathrm{C}}\beta_{i,1},
	\label{eq:penalty_sign_bit}
\end{equation}
which selects a unique encoding of zero. For $L=4$, the
magnitude and sign writing operator $W_i$ reduces to
\begin{equation}
	\begin{aligned}
		z_{i,0}&=\beta_{i,1}\oplus\beta_{i,2}
		\oplus\beta_{i,3}\oplus\beta_{i,4},\\
		z_{i,1}&=\beta_{i,2}\oplus\beta_{i,4},\\
		z_{i,2}&=\beta_{i,4},\\
		s_i^{\mathrm{out}}&=\sigma_i^{\mathrm{C}}\beta_{i,1}.
	\end{aligned}
	\label{eq:penalty_four_magnitude_encoding}
\end{equation}

This write-out admits seven CX gates and one CCX gate on
zero-initialized output bits. The writing network in
Supplementary Fig.~\ref{fig:penalty_update_circuit}b implements this map;
it is a constructive realization of the prefix encoding rather
than a count of the entire compiled update circuit.

\emph{Coordinate update and uncomputation.}
The complete reversible coordinate update is constructed as
\begin{equation}
	U_{a_i}=U_{\mathrm{stat},i}^{\dagger}
	U_{\mathrm{cmp},i}^{\dagger}W_i
	U_{\mathrm{cmp},i}U_{\mathrm{stat},i}.
	\label{eq:penalty_coordinate_update_circuit}
\end{equation}

Here, $U_{\mathrm{cmp},i}$ includes all comparison operands,
flags and intermediate computations required for its inverse.
With the input registers denoted by $\mathbf{x}_i$ and the
local workspace collectively denoted by $\mathrm{E}$, the
coordinate update satisfies
\begin{equation}
	\begin{aligned}
		U_{a_i}\lvert\mathbf{x}_i\rangle
		\lvert 0\rangle_{\mathrm{E}}\lvert 0\rangle_{\mathrm{O}}
		=\lvert\mathbf{x}_i\rangle
		\lvert 0\rangle_{\mathrm{E}}
		\lvert\widetilde{a}_i^{(t+1)}\rangle_{\mathrm{O}},
	\end{aligned}
	\label{eq:penalty_clean_coordinate_update}
\end{equation}
where $\mathrm{O}$ stores the new factor in sign--magnitude
form. Thus, the statistics and comparison workspaces are
restored to zero without discarding the updated factor. The
block update operators are obtained by composing the coordinate
updates in a fixed order:
\begin{equation}
	U_{\mathrm{A}}=U_{a_n}\cdots U_{a_1},\
	U_{\mathrm{B}}=U_{b_d}\cdots U_{b_1},
	\label{eq:penalty_block_update_circuits}
\end{equation}
where $U_{b_j}$ is constructed by interchanging row and column
indices. The updated parameter registers are retained for the
subsequent alternating rounds and final uncomputation. The
statistic and comparison recursions, prefix encoding and
inverse execution describe the logical structure of the
implemented circuits; circuit-wide gate reductions may change
the precise primitive-gate ordering.

The loss-difference and penalty-increment constructions follow
the same principle of separating objective-specific descriptors
from reusable computations. Circuit reuse is achieved within
each compatible objective family, without requiring identical
gate sequences across the two families.

\FloatBarrier
\Needspace{8\baselineskip}
\section{\texorpdfstring{Supplementary Methods~3\\[3pt]Register allocation and circuit complexity}{Supplementary Methods 3. Register allocation and circuit complexity}}\label{sm:3}

We characterize the logical resources of the complete reversible
learning and prediction procedure, including descriptor loading,
conditional updates, output delivery and uncomputation. Circuit
construction separates the numerical representation of the learning
objectives from the arithmetic and Boolean operations used to
implement their conditional minimizers. The following bounds
characterize constructive implementations of the shared update
modules; the reported experimental resources are obtained from
compiled gate sequences rather than from these asymptotic estimates.

\paragraph{Register allocation and arithmetic precision.}

Let $N_{\mathrm{pos}}$ denote the number of candidate rating
positions processed in one update of either parameter block, and
let $d_{\max}$ denote the maximum number of processed positions
incident on any row or column. For a dense input layout,
$N_{\mathrm{pos}}=nd$, including masked positions; a smaller
value is possible when the observation support is fixed during
compilation. Positions with variable observation masks cannot be
excluded on the basis of their runtime mask values. The objective
register contains $s$ qubits, with $K\leq 2^s$ valid objective
addresses. Let $p$ denote the width of each descriptor word and
$b_{\theta}$ the total descriptor width. For the loss-difference
and penalty-increment families, respectively,
\begin{equation}
	b_{\theta}=5p,\ b_{\theta}=Lp.
	\label{eq:descriptor_register_width}
\end{equation}

These widths are fixed within each compiled objective family.

For the loss-difference updates, let $D_f$ bound the absolute
values of the signed integer descriptors $d_{m,f}(r)$ across
all supported objectives. A common signed accumulator width
$w_{\ell}$ can be chosen such that
\begin{equation}
	\begin{aligned}
		w_{\ell}\geq p,\
		2^{w_{\ell}-1}>
		\max\{d_{\max}D_f,\,2^f\lambda\}.
	\end{aligned}
	\label{eq:common_loss_register_width}
\end{equation}
This is the family-wide version of
Eq.~\eqref{eq:loss_accumulator_width}. It accommodates every
partial masked sum and the scaled comparison threshold without
signed overflow. Each updated binary factor occupies one qubit.

For the penalty-increment updates, let
$w_z=\lceil\log_2(L+1)\rceil$ denote the magnitude width.
Each factor occupies $w_z+1$ qubits in sign--magnitude encoding,
including a canonical encoding of zero. The unsigned statistic
$H_i$, the magnitude $|C_i|$ and the signed correlation $C_i$
are allocated according to Eq.~\eqref{eq:penalty_statistic_widths},
using $w_{\mathrm{H}}$, $w_{\mathrm{C}}$ and $w_{\mathrm{C}}+1$ bits, respectively.
A common unsigned comparison width $w$ satisfies
\begin{equation}
	\begin{aligned}
		2^w>\max\bigl\{2^f(2L-1)d_{\max}L^2+2^p-1,
		2^{f+1}(4d_{\max}L)\bigr\}.
	\end{aligned}
	\label{eq:common_penalty_register_width}
\end{equation}

Here the conservative correlation bound used for allocation is
$4d_{\max}L$; the tighter bound for valid observed centered
ratings is $2d_{\max}L$. The common width is sufficient for
both operands in Eq.~\eqref{eq:penalty_comparison_operands}.
In the complexity analysis below, $w$ is additionally chosen
no smaller than the widths of the arithmetic operands and
intermediate product words used by the reference construction.
For the implemented penalty catalog, $p=4+f$ accommodates
the quantized increments. All arithmetic widths must be determined
from the supported numerical ranges before compiling the circuit.

Let $b_{\mathrm{par}}$ denote the width of an individual factor,
which equals $1$ or $w_z+1$ for the two families. With $J$ fixed
initializations and $T$ alternating rounds, retaining each newly
computed parameter block requires
\begin{equation}
	Q_{\mathrm{hist}}=JT(n+d)b_{\mathrm{par}}
	\label{eq:parameter_history_width}
\end{equation}
qubits, excluding the initial parameter blocks. For a reference
allocation that reuses cleaned local arithmetic registers, the
total logical width is
\begin{equation}
	\begin{aligned}
		Q={}Q_{\mathrm{in}}+b_{\theta}+Q_{\mathrm{hist}}
		+Q_{\mathrm{arith}}+Q_{\mathrm{sel}}
		+Q_{\mathrm{pred}}+Q_{\mathrm{out}},
	\end{aligned}
	\label{eq:logical_register_allocation}
\end{equation}
where $Q_{\mathrm{in}}$ includes the objective address, data,
initialization and query registers; $Q_{\mathrm{arith}}$ is the
allocated arithmetic workspace; $Q_{\mathrm{sel}}$ and
$Q_{\mathrm{pred}}$ account for model selection and prediction;
and $Q_{\mathrm{out}}$ counts the designated output register, if
present. Temporary loading and threshold-comparison registers are
included in the corresponding workspace allocations. Equation~\eqref{eq:logical_register_allocation}
describes a disjoint register allocation, not a lower bound on
qubit requirements. Alternative reversible schedules can trade
workspace against gate count and depth.

\paragraph{Gate-level synthesis and reduction.}

Boolean operations and integer arithmetic are compiled into
$X$, controlled-$X$ (CX) and doubly controlled-$X$ (CCX) gates.
An XOR is written into a target using CX operations, whereas a
binary conjunction is written using a CCX operation. Negative
controls are implemented by conjugating the corresponding control
wires with $X$ gates. Multi-controlled Boolean monomials are
reduced to the native gate set through reversible conjunctions.
For example, an $r$-controlled $X$ with $r\geq2$ admits a
clean-ancilla ladder using $r-2$ auxiliary qubits and $2r-3$
CCX gates, including the inverse computation. This construction
provides a linear-cost reference decomposition of multi-controlled
operations, without assuming that it is optimal for every circuit.

Shared arithmetic subexpressions are evaluated once when their
inputs remain unchanged and their results can be reused. Boolean
factorization follows identities over $\mathbb{F}_2$, including
$ab\oplus ac=a(b\oplus c)$. Intermediate results are retained
until their final use and then reversibly cleared. Circuit-level
simplification exploits the fact that the native gates are
self-inverse. For gates $g$ and $h_1,\ldots,h_r$ satisfying
$gh_j=h_jg$ for all $j$, the identity
\begin{equation}
	g h_r\cdots h_1 g=h_r\cdots h_1
	\label{eq:commuting_gate_cancellation}
\end{equation}
permits cancellation of the two occurrences of $g$. A sufficient
commutation condition for two controlled-$X$ gates is that neither
target is a control of the other. The condition applies also to
shared targets when the control values are unchanged. Gates are
not cancelled across a noncommuting operation. These transformations
preserve the reversible mapping, including the specified outputs
and workspace restoration.

The fixed-slot descriptor loader can be constructed using a
predefined default descriptor and address-controlled XOR corrections.
For an assigned address, an equality flag is computed, the required
descriptor bits are toggled under its control, and the flag is
uncomputed. The correction word is the bitwise XOR of the encoded
default and target descriptors. With fixed address width $s$,
this reference construction has the native gate-count bound
\begin{equation}
	G(L_{\mathrm{K}})=O\bigl(b_{\theta}+K(s+b_{\theta})\bigr),
	\label{eq:descriptor_loading_complexity}
\end{equation}
where $L_{\mathrm{K}}$ denotes the loading operator for $K$ objectives.
When the default descriptor and the allocated address and descriptor
registers remain unchanged, adding one assigned address requires
at most $O(s+b_{\theta})$ additional gates in this construction.
The bound concerns explicit address decoding and descriptor writing,
not the cost of obtaining the numerical descriptors from their
original loss or penalty functions.

\paragraph{Complexity of shared conditional updates.}

For the loss-difference arithmetic construction in
Eqs.~\eqref{eq:loss_reversible_lookup}--\eqref{eq:loss_coordinate_update_circuit},
a descriptor lookup costs $O(w_{\ell})$ native gates because the
rating alphabet has five elements. The conditional-increment adder
in Eq.~\eqref{eq:loss_adder_gate_decomposition} contains at most
$O(w_{\ell}^2)$ multi-controlled operations, each requiring at most
$O(w_{\ell})$ native gates under the clean-ancilla ladder above.
The resulting conservative addition bound is $O(w_{\ell}^3)$.
The constant-threshold comparator in
Eq.~\eqref{eq:loss_comparator_decomposition} requires at most
$O(w_{\ell}^2)$ native gates after the same decomposition.
Accounting for both parameter-block updates and their local
workspace uncomputation gives the per-round reference bound
\begin{equation}
	G_{\mathrm{round}}^{\mathrm{loss}}
	=O\bigl(N_{\mathrm{pos}}w_{\ell}^3
	+(n+d)w_{\ell}^2\bigr).
	\label{eq:loss_round_complexity}
\end{equation}

The accumulator, lookup and decomposition workspaces can be reused
across coordinates, giving an $O(w_{\ell})$ local arithmetic
workspace for this reference schedule. More efficient reversible
adders may reduce the gate-count bound. For local Boolean synthesis,
the expansion in Eq.~\eqref{eq:local_boolean_expansion} contains
at most $2^{d_i}$ terms at a coordinate of degree $d_i$. Excluding
the cost of generating objective-dependent coefficients, a direct
implementation of these terms requires at most $O(d_i2^{d_i})$
native gates for $d_i\geq1$. Coefficient computation and loading
must be included when the coefficients are supplied as runtime
inputs. The exponential dependence on local degree motivates the
arithmetic alternative for larger neighborhoods.

For the penalty-increment construction, the carry and borrow
recursions in Eqs.~\eqref{eq:penalty_adder_recursion} and
\eqref{eq:penalty_borrow_recursion} admit $O(w)$-gate reversible
implementations using fresh temporary bits and inverse computation.
With binary shift-and-add multiplication, each masked statistic
term requires at most $O(w(1+w_z))$ gates. Evaluating each adjacent
comparison requires at most $O(w(1+w_z))$ gates, including
multiplication by the fixed integer $2k-1$. The prefix encoding
in Eq.~\eqref{eq:penalty_prefix_encoding} requires fewer than
$2L$ CX gates, because the total number of bit transitions in
successive integers from $0$ to $L$ is
$\sum_{\ell=0}^{w_z-1}\lfloor L/2^{\ell}\rfloor<2L$.
One additional CCX gate writes the sign bit. The per-round bound
for both parameter blocks, including local inverse computation, is
\begin{equation}
	\begin{aligned}
		G_{\mathrm{round}}^{\mathrm{pen}}
		=O\bigl(N_{\mathrm{pos}}w(1+w_z)
		+(n+d)Lw(1+w_z)\bigr).
	\end{aligned}
	\label{eq:penalty_round_complexity}
\end{equation}

If all intermediate arithmetic results within one coordinate
are retained until that coordinate has been written, the local
workspace is bounded by $O((d_{\max}+L)w(1+w_z))$ qubits.
Cleaning this workspace between coordinate updates avoids
multiplying this local allocation by the number of training rounds.
The retained parameter history is accounted for separately in
Eq.~\eqref{eq:parameter_history_width}.

For either family, the forward training cost with $J$ fixed
initializations and $T$ rounds scales as
$O(JT G_{\mathrm{round}})$ under the corresponding reference
construction. Model selection, when required, and prediction
contribute additional costs $G_{\mathrm{sel}}$ and
$G_{\mathrm{pred}}$. These costs depend on the selected output
interface and are not included in the conditional-update bounds.
In particular, at fixed precision, parameter ranges, input layout
and initialization schedule, increasing the objective catalog does
not change the structure of the shared update modules. This
statement concerns circuit reuse rather than a quantum speedup
or a lower bound on alternative implementations.

\paragraph{Compilation and resource metrics.}
For reversible Boolean circuits, we report the native logical
gate count $G=N_{\mathrm{X}}+N_{\mathrm{CX}}+N_{\mathrm{CCX}}$, the total
number of allocated logical qubits and the circuit depth.
A phase-marking gate, when included in a complete phase circuit,
is accounted for separately from this Boolean gate count.
Logical depth is evaluated on the compiled gate sequence by
assigning each gate to the earliest layer consistent with the
preceding operations on all its incident wires. Gates on
disjoint sets of wires can occupy the same layer.
These metrics do not include hardware-specific routing,
error correction or physical gate times.

For the penalty-catalog reduction comparison, the same reversible
training and output specification is compiled with and without
commuting self-inverse gate cancellation. Within each configuration,
the descriptor-loader candidates are ranked by native gate count,
then total logical width and then circuit depth. Resource comparisons
use identical admissible input domains, output specifications
and workspace restoration requirements. Offline descriptor
preparation and circuit compilation costs are distinguished
from online logical circuit resources.

\FloatBarrier
\Needspace{8\baselineskip}
\section{\texorpdfstring{Supplementary Methods~4\\[3pt]Objective catalogs and numerical representations}{Supplementary Methods 4. Objective catalogs and numerical representations}}\label{sm:4}

\paragraph{Loss differences.}

The loss catalog comprises squared, absolute, Huber-type, asymmetric, truncated squared and additional smooth loss functions. For each loss, the five entries $\Delta_m(r)=\ell_m(r-2)-\ell_m(r-4)$ correspond to $r=1,\ldots,5$.

For fixed-point execution with $f$ binary fractional bits,
the loss differences are encoded as signed integers:
\begin{equation}
	d_{m,f}(r)=
	\operatorname{round}\bigl(2^f\Delta_m(r)\bigr).
	\label{eq:quantized_loss_difference}
\end{equation}

The corresponding decoded loss differences are
\begin{equation}
	\widetilde{\Delta}_{m,f}(r)
	=2^{-f}d_{m,f}(r).
	\label{eq:decoded_loss_difference}
\end{equation}

The regularization threshold is rescaled to $2^f\lambda$,
which is exactly representable for $\lambda=1$.
The conditional update of the first parameter block becomes
\begin{equation}
	\widetilde{a}_i^{(t+1)}
	=\mathbb{I}\left[
	\sum_j M_{ij}b_j^{(t)}d_{m,f}(R_{ij})
	>2^f\lambda
	\right].
	\label{eq:quantized_loss_update}
\end{equation}

The second parameter block is updated analogously.
In the absence of arithmetic overflow, each update exactly
minimizes the quantized objective over the current block
with the other block fixed. This objective is obtained by
replacing $\Delta_m(r)$ with $\widetilde{\Delta}_{m,f}(r)$
in Eq.~\eqref{eq:loss_equivalent_objective}.

\paragraph{Penalty increments.}

The penalty catalog comprises linear, quadratic and piecewise penalty functions. For $L=4$, the four descriptor entries are $\eta_m(k)=\rho_m(k)-\rho_m(k-1)$ for $k=1,\ldots,4$.

For fixed-point execution with $f$ binary fractional bits,
the penalty increments are encoded as nonnegative integers:
\begin{equation}
	\widetilde{\eta}_{m,f}(k)
	=\operatorname{round}\bigl(2^f\eta_m(k)\bigr),
	\label{eq:quantized_penalty}
\end{equation}
where rounding is to the nearest integer, with half-integer
values rounded upward. Define the decoded increment and the
integer adjacent difference as
\begin{equation}
	\bar{\eta}_{m,f}(k)=2^{-f}\widetilde{\eta}_{m,f}(k),
	\label{eq:decoded_penalty_increment}
\end{equation}
\begin{equation}
	D_{m,i,f}(k)=2^f\bigl[(2k-1)H_i-2|C_i|\bigr]
	+\widetilde{\eta}_{m,f}(k).
	\label{eq:penalty_integer_difference}
\end{equation}

The fixed-point magnitude is consequently
$\widetilde{z}_i^\star=\sum_{k=1}^{L}\mathbb{I}[D_{m,i,f}(k)<0]$.
Nearest-integer rounding preserves the nonnegativity and
ordering of the increments. The integer comparisons therefore
exactly minimize the conditional objective associated with
the quantized penalty
$\bar{\rho}_{m,f}(z)=\sum_{k=1}^{z}\bar{\eta}_{m,f}(k)$,
up to an additive constant, provided that the integer arithmetic
is exact and does not overflow.

\FloatBarrier
\Needspace{8\baselineskip}
\section{\texorpdfstring{Supplementary Methods~5\\[3pt]Experimental protocols and baseline implementations}{Supplementary Methods 5. Experimental protocols and baseline implementations}}\label{sm:5}

\paragraph{Finite-domain input encoding and evaluation panels.}

Each training
input contains four ordered three-bit tokens. A token
$u\in\{0,\ldots,7\}$ represents
$x=\lfloor u/4\rfloor$ and $y=(u\bmod 4)-1$.
For rank-one reconstruction, the four decoded responses form
a $2\times2$ matrix in row-major order. The admissible training
input domain therefore contains $8^4=4,096$ instances per task.

We distinguish exhaustive model verification from predictive
assessment. In the former, all 4,096 admissible training inputs
per task are evaluated against the exact finite-domain optimum.
The four query addresses per training input give 65,536
training--task--query combinations across the four tasks.
Predictive assessment uses three prespecified panels containing
4, 32 and 32 training--evaluation instances per task, respectively.
The expanded 32-instance panel is used for the main performance
comparison, and the remaining panels provide additional checks.
Each instance is fitted separately and evaluated using its
associated held-out queries or reconstruction targets. For the
expanded and repeated panels, each regression and classification
instance has two evaluation queries, each clustering instance has
16 evaluation points, and each reconstruction instance has four
noise-free matrix entries as evaluation targets. The archived
panel specifies the ordered training tokens, query addresses and
targets for all 272 instances.

\paragraph{Exact reference solver and scoring rules.}

Let $E_m(a,b)$ denote the integer objective score for candidate indices $a$ and $b$. The direct reference solver enumerates the $9\times9$ parameter pairs and selects the lexicographically first minimizer. Specifically,
\begin{equation}
	(a_m^\star,b_m^\star)=
	\operatorname*{lex\,min}_{(a,b)\in\mathcal{S}_m}(a,b),
	\label{eq:finite_domain_canonical_model}
\end{equation}
where $\mathcal{S}_m$ is the set of minimizers of $E_m(a,b)$
over $\{0,\ldots,8\}^2$. This exact reference tests recovery
of the prescribed canonical model independently of the
alternating update trajectory.

We additionally compare with study-specific finite-domain
adaptations of qBang, 2-QNSCD, ICD and Prog-QAOA. Each
stochastic optimizer is evaluated ten times per instance. These
comparisons assess the solution quality of the evaluated
adaptations, rather than reproducing the original experimental
settings of the published optimizers or establishing a
computational advantage under matched quantum resource budgets.

Classification assigns the
positive class when $ax+b>0$. Clustering assigns an evaluation
point to its nearest center, choosing the smaller center in case
of a tie. For regression and reconstruction, the integer prediction
encoding is divided by 2 before calculating MSE. Each deterministic
method contributes one metric value per instance. For stochastic
methods, metrics are first averaged over the ten runs for each
instance and then over the instances with equal weight. No
run-level uncertainty estimate is inferred from the reported
aggregate means alone.

\paragraph{Public rating datasets and data partitioning.}
We use MovieLens 100K and FilmTrust to assess rating prediction
on public data. MovieLens 100K contains 100,000 integer ratings
on a five-point scale; we use the distributed \texttt{u4.base}
and \texttt{u4.test} files as the initial development and test
pools, respectively. The FilmTrust archive contains 35,497
rating records on a scale of 0.5--4. Duplicate user--item pairs
are averaged before discretization, leaving 35,494 unique pairs.
Their ratings are mapped to the five-level scale by
\begin{equation}
	R_{ij}=1+\sum_{c\in\mathcal{C}}
	\mathbb{I}\bigl[\bar{R}_{ij}\geq c\bigr],
	\label{eq:filmtrust_discretization}
\end{equation}
where $\mathcal{C}=\{1.2,1.9,2.6,3.3\}$ denotes the set of
discretization thresholds and $\bar{R}_{ij}$ denotes the mean
of the original ratings for user--item pair $(i,j)$.
Using a NumPy permutation with random seed 20261129, we allocate
7,098 FilmTrust pairs to the initial test pool and the remaining
28,396 pairs to the development pool.

Five train--validation--test partitions are constructed per dataset.
Let $j_0=0$ for MovieLens 100K and $j_0=1$ for FilmTrust,
let $N_0$ be the size of the initial development pool and set
$k_0=\lfloor N_0/10\rfloor$. In the original partition, a
permutation with seed $2026121101+j_0$ reserves its first
$k_0$ development pairs for validation and retains the initial
test pool. The second partition permutes the development pool
with seed $78140931+j_0$ and divides it at
$\lfloor0.8N_0\rfloor$ and $\lfloor0.9N_0\rfloor$.
For the third, fourth and fifth partitions, validation and test
sets are drawn without replacement from the development pool,
excluding the first validation set and all subsequent previously
selected validation and test sets. The successive permutation
seeds are $248091+j_0$, $250317+j_0$ and $263011+j_0$.
For each draw, the first $k_0$ pairs form the test set, the next
$k_0$ form the validation set, and the remaining development
pairs not assigned to these two sets form the training set.
These partitions are fitted separately; their training sets
can overlap, and the five partitions are not treated as
independent population samples.

User and item identifiers are remapped using only the training
set, in descending order of training frequency with ties resolved
by the original identifiers. Validation and test pairs containing
users or items absent from training are excluded. The resulting
original partitions contain 72,000, 7,978 and 19,963
training, validation and test pairs for MovieLens 100K, and
25,557, 2,747 and 6,870 pairs for FilmTrust, respectively.
The four additional MovieLens partitions contain 64,000 training
pairs each and 7,974--7,992 test pairs; the additional FilmTrust
partitions contain 22,716--22,718 training pairs and
2,718--2,734 test pairs. All predictors within a partition
are evaluated on identical retained test keys. Model parameters,
feature construction and neighborhood statistics are determined
from training observations; validation observations are used
for hyperparameter selection, and test observations are used
for final evaluation.

\paragraph{Ordinal dual-block rating model.}
Each five-level rating is decomposed into four binary threshold
events $Y_{ij}^{(h)}=\mathbb{I}[R_{ij}\geq h]$, where
$h\in\{2,3,4,5\}$. The prediction for each event is
\begin{equation}
	p_{ij}^{(h)}=\mu_h+a_{ih}+b_{jh}+u_{ih}v_{jh},
	\label{eq:ordinal_model}
\end{equation}
where $\mu_h$ is the training mean of the threshold event,
$a_{ih}$ and $b_{jh}$ are user and item biases, and $u_{ih}$
and $v_{jh}$ are their corresponding scale factors. We fit
the model by alternating regularized least-squares updates
with penalties $\lambda_{\mathrm{b}}$ for biases and $\lambda_{\mathrm{s}}$ for
scale factors.

Let $\Omega_i$ be the set of items observed for user $i$ in
training, with $d_i=|\Omega_i|$. Omitting the threshold index,
set $t_{ij}=Y_{ij}-\mu-b_j$. For fixed item parameters, the
conditional objective over $(a_i,u_i)\in\mathbb{R}^2$ is
\[
	\sum_{j\in\Omega_i}(t_{ij}-a_i-u_i v_j)^2
	+\lambda_{\mathrm{b}} a_i^2+\lambda_{\mathrm{s}} u_i^2.
\]
Setting both partial derivatives to zero gives
\begin{equation}
	\begin{bmatrix}
		d_i+\lambda_{\mathrm{b}} &
		\displaystyle\sum_{j\in\Omega_i}v_j\\[2pt]
		\displaystyle\sum_{j\in\Omega_i}v_j &
		\displaystyle\sum_{j\in\Omega_i}v_j^2+\lambda_{\mathrm{s}}
	\end{bmatrix}
	\begin{bmatrix}a_i\\u_i\end{bmatrix}
	=
	\begin{bmatrix}
		\displaystyle\sum_{j\in\Omega_i}t_{ij}\\[2pt]
		\displaystyle\sum_{j\in\Omega_i}v_jt_{ij}
	\end{bmatrix}.
	\label{eq:ordinal_update}
\end{equation}

For $\lambda_{\mathrm{b}},\lambda_{\mathrm{s}}>0$, the coefficient matrix is
positive definite, so Eq.~\eqref{eq:ordinal_update} has a
unique real-valued solution. Interchanging users and items
gives the item update.

Let $\mathcal{Q}_{16}(x)=2^{-16}\operatorname{roundEven}(2^{16}x)$,
where $\operatorname{roundEven}$ rounds to the nearest integer
with ties to even. We store threshold means, initial values and
updated parameters with 16 binary fractional bits (Q16).
Item biases start at zero. For item $j$ with $n'_j$ training
observations, we divide the sum of its centered threshold
events by $n'_j+5$ and round the result to Q16 to initialize
its scale.

For the public datasets, we use $\lambda_{\mathrm{b}}=5$,
$\lambda_{\mathrm{s}}\in\{2,10,40\}$ and 12 alternating rounds per
threshold. We solve each system classically in floating-point
arithmetic and round the two coordinates separately to Q16
before updating the other block. When the off-diagonal term
is nonzero, this rounding need not give the joint minimizer
on the Q16 grid.

For prediction, we round the product in
Eq.~\eqref{eq:ordinal_model} before adding the biases.
Writing $\widetilde{p}_{ij}^{(h)}=\mu_h+a_{ih}+b_{jh}
+\mathcal{Q}_{16}(u_{ih}v_{jh})$, we obtain the second
prediction component
\begin{equation}
	s_2=1+\sum_{h=2}^{5}
	\operatorname{clip}_{[0,1]}\bigl(\widetilde{p}_{ij}^{(h)}\bigr).
	\label{eq:ordinal_prediction_component}
\end{equation}

\paragraph{Bias, factor and spectral prediction components.}
The complementary prediction component combines a bias-based
rank-four model with an ordinal spectral model. The former
estimates a training rating mean $\bar{r}$ and user and item
biases $\beta_i$ and $\chi_j$ by 30 regularized alternating
rounds starting from zero biases. It then fits rank-four user
and item factors $\mathbf{p}_i,\mathbf{q}_j\in\mathbb{R}^4$
to the training residuals by ten alternating ridge-regression
rounds, with the bias estimates fixed. Item factors are
initialized from independent Gaussian entries with mean zero
and standard deviation 0.15, using seed
$2026131103+100000j_0$. The prediction is
\begin{equation}
	r_{ij}^{\mathrm{fac}}(\omega)=
	\operatorname{clip}_{[1,5]}
	\bigl(\bar{r}+\beta_i+\chi_j
	+\mathcal{Q}_{16}(\omega\mathbf{p}_i^{\top}\mathbf{q}_j)\bigr),
	\label{eq:rating_factor_reference}
\end{equation}
with $\omega\in\{0,1/32,\ldots,1\}$. Bias regularization
is searched over $\{1,5,20\}$ and factor regularization
over $\{2,10,40\}$. Bias arithmetic uses Q16 integer updates;
the rank-four linear systems use floating-point solutions
with an integer residual-based rounding check and exact
fraction-free elimination when the rounding is ambiguous.

For the spectral model, let $n_i$ and $n'_j$ denote the training
observation degrees of user $i$ and item $j$. We form the
normalized training mask
\begin{equation}
	\mathcal{M}_{ij}=
	\frac{M_{ij}^{\mathrm{tr}}}
	{\sqrt{(n_i+10)(n'_j+10)}},
	\label{eq:normalized_rating_mask}
\end{equation}
where $M_{ij}^{\mathrm{tr}}$ indicates a training observation.
A randomized singular value decomposition uses a Gaussian
projection of width 28, seed 909 and two subspace iterations.
The leading singular direction is discarded. The next 12
left and right singular-vector coordinates are scaled by the
square roots of the user and item counts, respectively, clipped
to $[-3,3]$ and augmented with an intercept. The retained
feature dimension is selected from $\{4,12\}$, excluding
the intercept. The ordinal spectral model alternates ridge
updates of user coefficients on item features and item
coefficients on user features for 12 rounds, separately for
the four threshold events. The intercept regularization is 5,
and the feature regularization is selected from $\{5,25,80\}$.
Parameters and features are quantized to Q16.

Let $\pi_{ij}^{(h)}$ denote the spectral estimate of threshold
event $h$, rounded to Q16 and then clipped to $[0,1]$.
Its mean-type and median-type ordinal
readouts are
\begin{align}
	r_{ij}^{\mathrm{mean}}
	&=1+\sum_{h=2}^{5}\pi_{ij}^{(h)},\\
	r_{ij}^{\mathrm{med}}
	&=1+\sum_{h=2}^{5}
	\mathbb{I}[\pi_{ij}^{(h)}\geq 1/2].
\end{align}

At each interpolation, we round the weighted difference
before adding it to the baseline. We first combine the
readouts as
\[
	r_{ij}^{\mathrm{sp}}=r_{ij}^{\mathrm{mean}}+
	\mathcal{Q}_{16}\!\left(\nu
	(r_{ij}^{\mathrm{med}}-r_{ij}^{\mathrm{mean}})\right),
\]
with $\nu\in\{0,1/4\}$. A degree-dependent weight
$\zeta\in\{0,1/4,1/2,3/4,1\}$ then gives
\begin{equation}
	s_1=\operatorname{clip}_{[1,5]}
	\left[r_{ij}^{\mathrm{fac}}+
	\mathcal{Q}_{16}\!\left(\zeta
	(r_{ij}^{\mathrm{sp}}-r_{ij}^{\mathrm{fac}})\right)\right].
	\label{eq:rating_first_component}
\end{equation}

Low- and high-degree groups are defined by whether $n_i n'_j$
exceeds the median of this product over the retained validation
keys. The cutoff and the two group-specific weights are fixed
before testing.

\paragraph{Training-only residual correction and prediction fusion.}
The residual correction $\delta$ uses the bias-only residual
$e_{ij}=R_{ij}-\bar{r}-\beta_i-\chi_j$ on observed training
pairs and zero elsewhere. For two users $i$ and $i'$, let
$\mathcal{C}_{ii'}=\Omega_i\cap\Omega_{i'}$ and
$c_{ii'}=|\mathcal{C}_{ii'}|$. Their similarity is given by
\begin{equation}
	w_{ii'}=\frac{c_{ii'}}{c_{ii'}+20}
	\frac{\sum_{j\in\mathcal{C}_{ii'}}e_{ij}e_{i'j}}
	{\sqrt{\max\{D_{ii'},10^{-30}\}}},
	\label{eq:rating_residual_similarity}
\end{equation}
where $D_{ii'}$ is the product of the two squared-residual
sums over their co-observed items. Self-similarities are set
to zero. The same construction on the transposed residual
matrix defines item similarities. The 40 largest similarities
on each side are retained, clipped to $[0,1]$ and quantized
to Q16. Denote the resulting user and item neighbor sets by
$\mathcal{N}_i$ and $\mathcal{N}'_j$, and their decoded weights
by $\bar{w}_{ii'}$ and $\bar{w}'_{jj'}$. The residual correction is
\begin{equation}
	\delta_{ij}=\mathcal{Q}_{16}\!\left(
	\frac{\displaystyle
		\sum_{i'\in\mathcal{N}_i}\bar{w}_{ii'}e_{i'j}
		+\sum_{j'\in\mathcal{N}'_j}\bar{w}'_{jj'}e_{ij'}}
	{\displaystyle 1+
		\sum_{i'\in\mathcal{N}_i}\bar{w}_{ii'}M_{i'j}^{\mathrm{tr}}
		+\sum_{j'\in\mathcal{N}'_j}\bar{w}'_{jj'}M_{ij'}^{\mathrm{tr}}}\right).
	\label{eq:rating_residual_correction}
\end{equation}

Here the residual entries in the readout are their Q16-decoded
values. The unit denominator offset shrinks the correction
when few positively weighted observations are available.

For the queried pair $(i,j)$, let $\delta=\delta_{ij}$.
The final rating prediction is
\begin{equation}
	\widehat{R}_{ij}=\operatorname{clip}_{[1,5]}
	\left[s_1+\mathcal{Q}_{16}\!\left(
	\gamma(s_2-s_1)+\xi\delta\right)\right],
	\label{eq:rating_fusion}
\end{equation}
where $\gamma$ has separate low- and high-degree values and
$\xi$ is the residual-correction weight. All three weights
are selected from $\{0,1/4,1/2,3/4,1\}$. The integer
implementation uses the weights $4\gamma$ and $4\xi$ on
the Q16 integer encodings of $s_2-s_1$ and $\delta$.
It divides the sum of the two products by four and rounds
once to the nearest integer with ties to even. It then adds
the result to the encoded $s_1$ and clips the prediction to
the rating range.

\paragraph{Hyperparameter selection and rating reference predictors.}
Hyperparameters are selected separately for each data partition
through three successive validation searches. The first search
considers 297 bias--factor--shrinkage configurations, the second
considers 300 spectral and readout configurations with the first
component fixed, and the third considers 375 ordinal scale and
fusion configurations with the preceding components fixed.
For a candidate configuration $\boldsymbol{\vartheta}$ in the current
search set $\mathcal{H}$, let $e_1(\boldsymbol{\vartheta})$ and
$e_2(\boldsymbol{\vartheta})$ be its validation root mean squared error
(RMSE) and mean absolute error (MAE), respectively. For each
metric $k\in\{1,2\}$, let
$\mathcal{E}_k^+=\{e_k(\boldsymbol{\vartheta}'):\boldsymbol{\vartheta}'\in\mathcal{H},\,
e_k(\boldsymbol{\vartheta}')>0\}$ be the set of strictly positive errors.
We normalize by the smallest positive error. If every
candidate has zero error for a metric, a unit scale keeps
all its normalized errors at zero.
\begin{equation}
	r_k(\boldsymbol{\vartheta})=\frac{e_k(\boldsymbol{\vartheta})}{D_k},
	\qquad
	D_k=\begin{cases}
		\min\mathcal{E}_k^+, & \mathcal{E}_k^+\ne\varnothing,\\
		1, & \mathcal{E}_k^+=\varnothing.
	\end{cases}
	\label{eq:normalized_validation_errors}
\end{equation}

The selected configuration minimizes, in lexicographic order,
\begin{equation}
	\left(\max_{k\in\{1,2\}}r_k(\boldsymbol{\vartheta}),\,
	\sum_{k=1}^{2}r_k(\boldsymbol{\vartheta}),\,
	\operatorname{key}(\boldsymbol{\vartheta})\right),
	\label{eq:joint_validation_selection}
\end{equation}
where $\operatorname{key}(\boldsymbol{\vartheta})$ is a deterministic
configuration-order tie-breaker. In the first search the key
orders the shrinkage weight, bias regularization and factor
regularization; in the second and third searches it is the
ordered hyperparameter tuple. This stagewise procedure jointly
considers both validation metrics within each search but does
not perform a global search over the Cartesian product of all
component hyperparameters. The final parameters and weights
are frozen before scoring the test keys.

Six study-specific rating reference predictors are evaluated.
The shrinkable rank-four, bias-only and unshrunk rank-four
predictors use the bias and factor structure of
Eq.~\eqref{eq:rating_factor_reference}, with a validation-selected
factor weight, a fixed zero weight and a fixed unit weight,
respectively. The jointly tuned variants use their permitted
weight sets and joint validation selection. The sequentially
tuned bias and rank-four predictors first select the bias
regularization using validation error; the rank-four variant
then selects factor regularization with the bias configuration
fixed. The ordinal spectral reference includes the bias--factor
and ordinal spectral prediction components, without the
additional ordinal bias--scale and neighborhood corrections
of the final model. These are reference predictors implemented
for the present comparison, rather than direct reproductions
of external recommender-system implementations.

\paragraph{Rating evaluation and reversible validation.}
For each retained test set $\Omega_{\mathrm{te}}$, we compute
\begin{align}
	\mathrm{RMSE}
	&=\sqrt{\frac{1}{|\Omega_{\mathrm{te}}|}
		\sum_{(i,j)\in\Omega_{\mathrm{te}}}
		(\widehat{R}_{ij}-R_{ij})^2},\\
	\mathrm{MAE}
	&=\frac{1}{|\Omega_{\mathrm{te}}|}
	\sum_{(i,j)\in\Omega_{\mathrm{te}}}
	|\widehat{R}_{ij}-R_{ij}|.
\end{align}

To quantify test-user sampling uncertainty, we perform 5,000
paired user-cluster bootstrap replicates separately for each
partition. Users are resampled with replacement and all their
retained test ratings and paired predictions are included in
the corresponding replicate. For each metric, the improvement
is defined as the minimum error among the six reference
predictors minus the error of the proposed predictor. The
lowest-error reference is reselected in every bootstrap
replicate. The 2.5th and 97.5th percentiles of the resulting
improvements form the 95\% confidence interval. The predictions
remain fixed during resampling; the intervals quantify test-user
sampling variation, not uncertainty from retraining or
hyperparameter selection. No adjustment for multiple comparisons
is applied.

For the full public datasets, model fitting, spectral decomposition
and neighborhood construction are performed on a classical computer.
Only the Q16 fusion readout in Eq.~\eqref{eq:rating_fusion} is
compiled into a reversible circuit. Its outputs are checked against
the classical integer readout on all 69,664 test predictions across
the ten partitions and 900 additional boundary cases, including
rounding and clipping cases. Separate small-graph experiments
validate the complete reversible ordinal training procedure for
an individual threshold event, using $\lambda_{\mathrm{b}}=5$ and
$\lambda_{\mathrm{s}}=2$. For $2\times2$ graphs, the last entry is held
out and all $5^3$ configurations of the three observed ratings
are combined with the four ordinal thresholds, yielding 500
cases for each of two and twelve update rounds. For $6\times6$
graphs, the bottom-right entry is held out. The structured
inputs assign rating 5 when a user and an item are both below
their respective cut indices or both at or above them, and
rating 1 otherwise. The zero-based user and item cut indices
are chosen independently from $\{2,3,4\}$; each pattern is
evaluated with and without replacing its first observed
rating by 2, and with all four ordinal thresholds. These
72 structured cases are supplemented by 16 random cases
using seed 267, with each observed rating drawn uniformly
from $\{1,\ldots,5\}$ and the threshold drawn uniformly
from $\{2,\ldots,5\}$. The resulting 88 distinct
input--threshold cases are evaluated for twelve rounds. The
small-graph implementation
uses reversible arithmetic with Q16 rounding and is checked
against an independent rational-arithmetic reference with the
same rounding rule at each update. These two protocols distinguish
reversible prediction fusion on full public data from complete
reversible training on small graphs.

The archived author-side verification environment uses Python
3.12.14 and NumPy 2.3.5, with a single BLAS thread for the
public rating computations. The input partitions, configuration
choices and ordered Q16 prediction checksums are recorded
in the accompanying reproducibility archive.

\FloatBarrier
\Needspace{8\baselineskip}
\section{\texorpdfstring{Supplementary Methods~6\\[3pt]Additional learning and rating prediction results}{Supplementary Methods 6. Additional learning and rating prediction results}}\label{sm:6}

\paragraph{Additional held-out evaluations.}

Evaluations on independently generated held-out instances reveal a performance pattern consistent with the expanded 32-instance panel in Table~1 of the main text. Supplementary Methods~5 describes the three panels.

Additional held-out rating experiments distinguish numerical agreement
with the reference optimizer from predictive performance. In particular,
lower-precision penalty updates can yield smaller held-out prediction
errors despite producing models that differ from the exact rational
reference.

\FloatBarrier
\Needspace{8\baselineskip}
\section{\texorpdfstring{Supplementary Methods~7\\[3pt]Adaptive label access and dynamic programming}{Supplementary Methods 7. Adaptive label access and dynamic programming}}\label{sm:7}

\paragraph{Certified threshold decisions under partial label access.}

To characterize the data-access requirements of reliable threshold
decisions, we consider a ring graph with $n$ binary labels
$\mathbf{x}\in\{0,1\}^{n}$. Let $\mathbf{S}$ denote the cyclic
shift matrix, $\mathbf{I}$ the identity matrix and $\mathbf{e}_i$
the $i$th standard basis vector. The positive integer weight
vector $\mathbf{w}$ is obtained by rescaling
$(3\mathbf{I}-\mathbf{S}-\mathbf{S}^{\top})^{-1}
(\mathbf{e}_1+\mathbf{e}_2)$ while preserving relative weights.
The weights are computed by exact rational elimination and
reduced by their common integer divisor. Defining
$W_{\mathrm{\Sigma}}=\sum_i w_i$, the target decision is
\begin{equation}
	g(\mathbf{x})=\mathbb{I}\left[
	\sum_i w_i x_i>\frac{5W_{\mathrm{\Sigma}}}{8}\right].
	\label{eq:ring_decision}
\end{equation}

Equivalently, the integer threshold is
$\kappa=\lfloor5W_{\mathrm{\Sigma}}/8\rfloor+1$.
Let $s$ denote a partial observation state, with $\mathcal{O}$
and $\mathcal{U}$ representing the sets of observed and
unobserved nodes, respectively. The complete weighted sum is
bounded by
\begin{equation}
	L_s=\sum_{i\in\mathcal{O}}w_i x_i,\
	H_s=L_s+\sum_{j\in\mathcal{U}}w_j.
	\label{eq:ring_bounds}
\end{equation}

The bounds are attained by setting all unobserved labels to
zero or one, respectively. Thus a positive decision is
certified when $L_s\geq\kappa$, and a negative decision is
certified when $H_s<\kappa$. If neither condition holds,
both decisions remain possible. These conditions are necessary
and sufficient for a decision that agrees with every completion
of the observed labels, independently of the label prior.
The fixed strategy queries nodes in decreasing order of
weight, breaking ties by increasing node index. It stops as
soon as either condition holds.
The adaptive strategy selects the next node according to the
current observation state and the specified label prior.

\paragraph{Label distributions and optimal adaptive access.}

We evaluate rings of $n\in\{6,8,10\}$ under four fully
supported label distributions. Let $\pi(\mathbf{x})$ denote
an unnormalized positive probability mass. The independent
uniform prior has $\pi(\mathbf{x})=1$. The neighbor-agreement
prior assigns mass $4^{A(\mathbf{x})}$, where
$A(\mathbf{x})=\sum_i\mathbb{I}[x_i=x_{i-1}]$ and the indices
are cyclic. The near-threshold prior assigns mass
$1+15\mathbb{I}[|8\mathbf{w}^{\top}\mathbf{x}-5W_{\mathrm{\Sigma}}|
\leq W_{\mathrm{\Sigma}}]$. The heterogeneous independent prior assigns
mass $\prod_{i=1}^{n}p_i^{x_i}(10-p_i)^{1-x_i}$, where the
sequence $(1,8,2,7,4,9)$ is repeated to length $n$ and $p_i/10$
is the probability of label one. Each prior is normalized by
its total mass over the $2^n$ complete labelings.

Let $\mathcal{C}(s)$ be the set of labelings consistent with
$s$, and define the state mass
\begin{equation}
	M(s)=\sum_{\mathbf{x}\in\mathcal{C}(s)}\pi(\mathbf{x}).
	\label{eq:ring_state_mass}
\end{equation}

For any unread node $j$, the two successor states $s_{j,0}$
and $s_{j,1}$ partition $\mathcal{C}(s)$, so their masses
sum to $M(s)$. The conditional probability is therefore
$p_{j,v}(s)=M(s_{j,v})/M(s)$.

For an unresolved observation state, the minimum expected
number of additional label reads is characterized by the
Bellman recursion
\begin{equation}
	V(s)=1+\min_{j\in\mathcal{U}(s)}
	\sum_{v=0}^{1}p_{j,v}(s)V(s_{j,v}),
	\label{eq:adaptive_expected_reads}
\end{equation}
with $V(s)=0$ for resolved states. For a positive remaining
read budget $b$, the maximum probability of resolving the
decision without error is given by
\begin{equation}
	P_b(s)=\max_{j\in\mathcal{U}(s)}
	\sum_{v=0}^{1}p_{j,v}(s)P_{b-1}(s_{j,v}),
	\label{eq:adaptive_budget}
\end{equation}
with $P_b(s)=1$ for resolved states and $P_0(s)=0$ for
unresolved states. Each recurrence follows by conditioning on
the first queried node and optimizing the remaining subproblem.
Induction on the number of unread labels for $V$, or on the
remaining budget for $P_b$, establishes optimality among
adaptive policies that certify decisions without error.

For exact evaluation, we avoid floating-point conditional
probabilities by defining the integer-valued quantities
$A(s)=M(s)V(s)$ and $D_b(s)=M(s)[1-P_b(s)]$.
For unresolved states, Eqs.~\eqref{eq:adaptive_expected_reads}
and \eqref{eq:adaptive_budget} become
\begin{align}
	A(s)&=M(s)+\min_{j\in\mathcal{U}(s)}
	\sum_{v=0}^{1}A(s_{j,v}),
	\label{eq:ring_mass_expected_reads}\\
	D_b(s)&=\min_{j\in\mathcal{U}(s)}
	\sum_{v=0}^{1}D_{b-1}(s_{j,v}).
	\label{eq:ring_mass_budget}
\end{align}

For resolved states, $A(s)=D_b(s)=0$; for unresolved states,
$D_0(s)=M(s)$. The integer masses of complete labelings are
initialized from the specified prior, and the state masses and
optimal values are evaluated from fully observed states toward
the empty state $s_0$. The optimal expected read count and
budget-dependent completion probability are respectively
$A(s_0)/M(s_0)$ and $1-D_b(s_0)/M(s_0)$.
The two dynamic programs optimize distinct criteria, so the
optimal policy may depend on the read budget. A single decision
tree is not assumed to be optimal across all budgets.

\paragraph{Dynamic programming complexity and access costs.}

Each node has three possible observation states: unread,
observed zero or observed one. The number of states with $k$
observed nodes is $\binom{n}{k}2^k$, giving
\begin{equation}
	N_{\mathrm{state}}=\sum_{k=0}^{n}\binom{n}{k}2^k=3^n.
	\label{eq:ring_state_count}
\end{equation}

Each such state has at most $n-k$ admissible query actions.
Summing over all states yields
\begin{equation}
	\sum_{k=0}^{n}(n-k)\binom{n}{k}2^k=n3^{n-1}.
	\label{eq:ring_action_count}
\end{equation}

The exact state masses can be propagated from the $2^n$
complete labelings without enumerating all completions separately
for every partial state. With constant-time array access and
scalar integer operations, state construction and the expected-read
dynamic program require $O(n3^n)$ time. Its value and action
tables require $O(3^n)$ scalar storage, excluding an explicit
ternary state matrix, which requires $O(n3^n)$ storage.

For a maximum budget $B\leq n$, evaluating
Eq.~\eqref{eq:ring_mass_budget} for all budgets through $B$
requires at most $O(Bn3^n)$ time and $O((B+1)3^n)$ value-table
storage. In particular, the full-budget implementation has
$O(n^2 3^n)$ time and $O(n3^n)$ storage, including the
explicit state matrix. These bounds count arithmetic operations
and scalar entries rather than bit operations; exact integer
arithmetic costs also depend on the bit lengths of the masses
and weights. The bounds are worst-case offline costs and can
be reduced by pruning already certified states.

Once a policy is tabulated, online label access requires one
read per selected node and at most $n$ reads per input. A budget
that is exhausted before certification results in an unresolved
decision, not a guessed label. The expected-read policy stores
the minimizing action for each state, whereas budget-dependent
actions can be recovered from the corresponding value tables.
No online prior estimation or access to unread labels is assumed.
The expected-read policy is replayed over every complete labeling
to verify decision correctness, and the optimal completion
probabilities are computed separately for each read budget.
The ring-graph experiments thus characterize classical label-access
requirements under known priors, with offline strategy construction
accounted for separately from online label reads; they do not
establish a quantum query speedup.

\Needspace{9\baselineskip}
\paragraph{Adaptive label access for reliable prediction.}

\label{sec:results_access}

Beyond the computational resources required to evaluate a prediction,
we investigate the amount of input information needed to determine
that prediction without error. We consider weighted threshold
decisions on ring graphs with 6, 8 and 10 binary labels under
four label priors: independent fair labels, adjacent-label agreement,
near-threshold weighting and independent heterogeneous label
probabilities. Fixed weight-ordered access is compared with adaptive
label selection.

\begin{figure*}[!t]
	\centering
	\includegraphics[width=\textwidth]{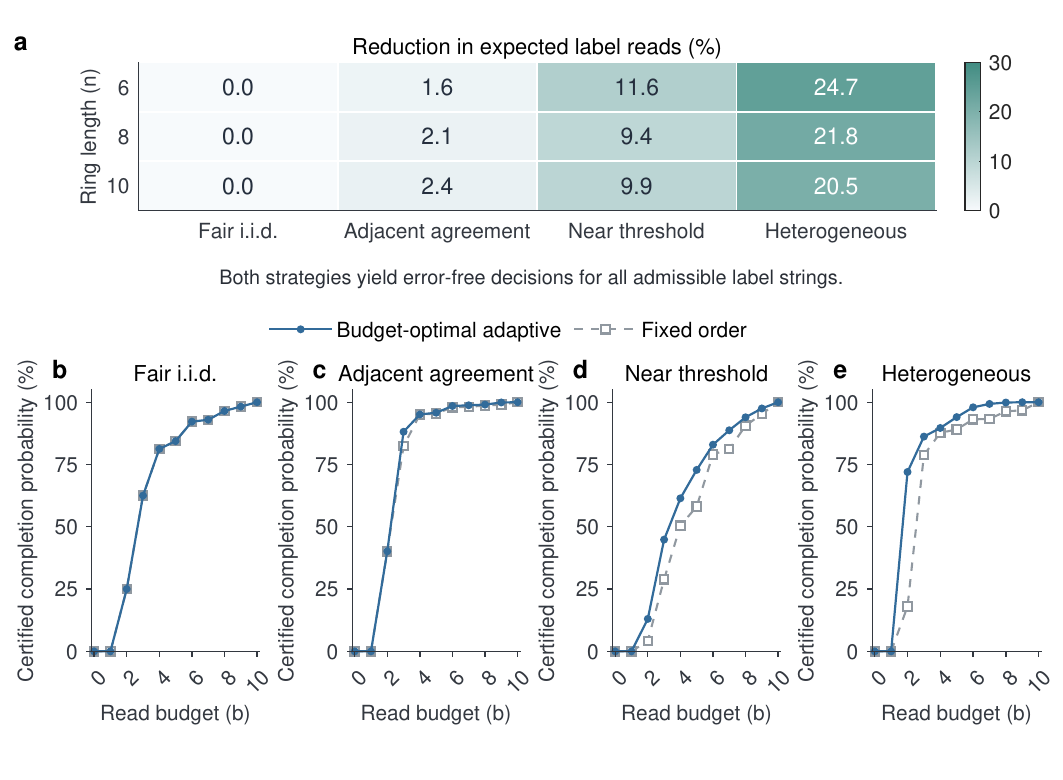}
	\caption{\textbf{Adaptive label access for reliable prediction.}
		\textbf{a,} Percentage reduction in expected label reads
		achieved by adaptive selection relative to fixed
		weight-ordered access on ring graphs with $n=6$, 8 and
		10 nodes under four label priors: fair independent and
		identically distributed (i.i.d.) labels, adjacent-label
		agreement, near-threshold weighting and independent
		heterogeneous label probabilities.
		The adaptive policy minimizes the expected number of
		label reads.
		Both strategies yield error-free decisions for all
		admissible label assignments at each ring length.
		\textbf{b--e,} Certified completion probabilities within
		a prescribed read budget $b$ for a 10-node ring under
		fair i.i.d. labels (\textbf{b}), adjacent-label agreement
		(\textbf{c}), near-threshold weighting (\textbf{d}) and
		heterogeneous label probabilities (\textbf{e}).
		Solid blue and dashed grey lines denote budget-optimal
		adaptive selection and fixed-order access, respectively.
		The two curves coincide under the fair i.i.d. prior.
		Completion probabilities are computed over all 1,024
		admissible label assignments, weighted by their
		corresponding prior probabilities.
		Adaptive policies are optimized separately for each
		read budget, and a decision is returned only when
		certified by the observed labels.
		The reported costs quantify online label reads using
		classical decision trees, excluding offline policy
		construction costs.}
	\label{fig:adaptive_label_access}
\end{figure*}

Both strategies use identical lower and upper bounds on the complete
weighted sum and terminate only when the threshold decision is
certified. Exhaustive evaluation over all admissible label assignments
yields zero decision errors for both strategies at every tested
ring length. The comparison thus concerns the information required
to obtain a correct decision, rather than a trade-off between data
access and prediction accuracy.

The benefits of adaptive access depend strongly on the label prior
(Supplementary Fig.~\ref{fig:adaptive_label_access}a). Under independent fair labels, adaptive and fixed-order
strategies require identical expected numbers of reads. Adaptive
selection reduces the expected number of reads under the other
three priors, demonstrating the importance of the underlying label
distribution in determining data-access costs.

For the 10-node ring, adaptive selection reduces the expected read
count from 5.1233 to 4.6140 under the near-threshold prior and
from 3.4689 to 2.7580 under the heterogeneous prior, corresponding
to reductions of 9.9\% and 20.5\%, respectively. The largest
relative reduction across the evaluated configurations is 24.7\%,
obtained for the six-node ring under heterogeneous label probabilities.

We further evaluate the probability of completing an error-free
decision within a prescribed read budget (Supplementary Fig.~\ref{fig:adaptive_label_access}b--e). For the
10-node ring under the heterogeneous prior, the budget-optimal
adaptive strategy achieves a completion probability of 0.72
within two reads, compared with 0.18 for fixed-order access.
Under the near-threshold prior, the corresponding probabilities
within five reads are 0.7283 and 0.5809. Under adjacent-label
agreement, adaptive access increases the probability of completion
within three reads from 0.8234 to 0.8814. By contrast, the
completion curves coincide across all tested budgets under the
independent fair prior.

The policy minimizing the expected number of reads need not
simultaneously maximize the completion probability at every
budget. Among the evaluated priors, a single decision tree
attains the optimal completion probabilities across all budgets
only in the independent fair setting. For the other priors,
optimal access policies can depend on the available read budget.

These results identify label distributions and partially observed
information as important determinants of prediction cost. Once the
available observations certify the threshold decision, the remaining
labels need not be accessed, irrespective of the computational
procedure used to evaluate the full prediction. The observed
reductions characterize online data-access savings achieved by
classical adaptive decision trees, with offline strategy construction
accounted for separately, rather than establishing a quantum
query speedup.

\FloatBarrier

\end{document}